\documentclass[a4paper,fleqn]{cas-sc}

\usepackage[authoryear,longnamesfirst]{natbib}
\usepackage{placeins}
\def\tsc#1{\csdef{#1}{\textsc{\lowercase{#1}}\xspace}}
\tsc{WGM}
\tsc{QE}
\usepackage{amsmath,amssymb}
\usepackage{placeins}
\usepackage{amsthm}
\newtheorem{assumption}{Assumption}

\newtheorem{theorem}{Theorem}

\begin{document}
\let\WriteBookmarks\relax
\def\floatpagepagefraction{1}
\def\textpagefraction{.001}

\shortauthors{S. Liu et al.}
\shorttitle{Reduced-order prediction of geometric surface evolution}

\title[mode=title]{A Reduced-Order Lagrangian Neural Operator with Physics-Attention for Learning Geometric PDE-Driven Surface Evolution}

\author[1]{Shengjun Liu}[orcid=0000-0002-3222-5656]
\ead{shjliu.cg@csu.edu.cn}
\credit{Writing -- review \& editing, Writing -- original draft,
        Resources, Methodology, Conceptualization}

\author[1]{Zhenyu Wang}
\ead{zhywang_csu@csu.edu.cn}
\credit{Writing -- review \& editing, Writing -- original draft,
        Validation, Software, Methodology, Investigation, Conceptualization}

\author[1]{Hanchao Liu}
\cormark[1]
\ead{hchliu@csu.edu.cn}
\credit{Writing -- review \& editing, Writing -- original draft,
        Software, Methodology, Data curation, Conceptualization}

\author[2]{Jorge Gul\'in-Gonz\'alez}[orcid=0000-0001-7912-2665]
\ead{gulinj@uci.cu}
\credit{Writing -- review \& editing, Validation}

\affiliation[1]{
    organization={Central South University},
    addressline={Lushan South Road},
    city={Changsha},
    postcode={410083},
    state={Hunan},
    country={China}
}

\affiliation[2]{
    organization={Centro de Estudios de Matem\'atica Computacional (CEMC),
                  Universidad de las Ciencias Inform\'aticas (UCI)},
    city={La Habana},
    country={Cuba}
}

\cortext[1]{Corresponding author}

\newcommand{\methodname}{MS-RPA-LNO}

\begin{abstract}
In geometric PDE-driven surface evolution, each update changes the
geometry that governs subsequent motion. Moving-mesh solvers repeatedly
update geometry-dependent operators on the evolving mesh, and learned
full-mesh time-steppers advance every vertex. In both cases, a finer
mesh increases the work required throughout the rollout. We introduce
MS-RPA-LNO, a reduced-order Lagrangian neural operator that separates
temporal evolution from full-mesh reconstruction. Its time-stepper
combines multi-scale neighborhood features with Physics-Attention to
predict a block of frame-averaged velocities on sparsely sampled surface
points in a single evaluation. Integrating these velocities produces a
reduced trajectory from which a geometry-aware lifting operator
reconstructs the evolving surface at different mesh resolutions.
We evaluate second-order mean curvature flow and fourth-order Willmore
flow on the same partition of initial geometries using flow-specific
numerical references. The longest rollouts reach $10$ and $25$ times
the duration of the respective training trajectories, corresponding to
$400$ and $1{,}000$ frame intervals. At the final reported horizon for
each dataset and flow, MS-RPA-LNO reduces the full-mesh vertex-position
mean squared error relative to the best baseline by $70.1$--$99.7\%$ for
mean curvature flow and $46.3$--$74.6\%$ for Willmore flow. On the Bob
mesh, complete rollouts are $274$ and $377$ times as fast as the
respective Runge--Kutta and finite-element reference solvers. These
results show that sparse Lagrangian evolution supports accurate
long-horizon prediction on full-resolution surface meshes at lower
computational cost.
\end{abstract}


\begin{highlights}
\item A neural operator advances mean curvature and Willmore flows on sparse points.
\item One predicted point trajectory can be evaluated on meshes of different resolutions.
\item Willmore flow prediction on the Bob surface yields a 377-fold speedup over FEMuS.
\end{highlights}

\begin{keywords}
PDEs on complex geometries \sep
Geometric partial differential equations \sep
Surface evolution \sep
Lagrangian neural operators \sep
Reduced-order modeling \sep
Mean curvature flow \sep
Willmore flow
\end{keywords}

\maketitle

\section{Introduction}
\label{sec:introduction}

Partial differential equations (PDEs) on complex geometries describe
many important phenomena in science and engineering. The airflow
around a vehicle, for example, depends on the shape of its
body~\cite{elrefaie2024drivaernetpp}. In arteries, blood flow is
coupled to the deformation of the vessel
walls~\cite{figueroa2006coupled}.
This dependence on geometry poses a numerical challenge.
For problems posed in a volume, the discretization
must account for the shape of the boundary.
In unfitted finite
elements, for example, how the boundary cuts the background mesh
can degrade the conditioning of the discrete
system~\cite{burman2012fictitious}. For equations posed directly on
a surface, intrinsic operators such as the Laplace--Beltrami operator
depend on the surface metric. Approximating the surface then introduces
a geometric error in addition to the error from discretizing the
PDE~\cite{dziuk1988finite,demlow2009higher}.

A more demanding case arises when a geometric PDE (GPDE) governs the
motion of the surface itself. The surface serves as both the
computational domain and the unknown. Its current geometry determines
the velocity, and the resulting deformation changes the differential
operators that govern subsequent motion. Such evolution laws arise
in surface fairing and models of membrane
relaxation~\cite{taubin1995signal,bobenko2005discrete,helfrich1973elastic,barrett2008parametric}.
Let $\mathcal{S}(t)\subset\mathbb{R}^{3}$ denote the surface at time $t$.
In a normal-motion parametrization, a point
$\mathbf{x}(t)\in\mathcal{S}(t)$ satisfies
\begin{equation}
\frac{\partial \mathbf{x}}{\partial t}
=
V_n(\mathbf{x},t)\,\mathbf{n}(\mathbf{x},t).
\label{eq:intro_normal_velocity}
\end{equation}
Here, $\mathbf{n}$ is the unit surface normal and $V_n$ is the normal
velocity prescribed by the flow law on the current surface.
Mean curvature flow (MCF) decreases surface area through a second-order
law driven by mean curvature. Willmore flow decreases bending energy
through a fourth-order law that also involves the surface Laplacian of
mean curvature~\cite{kovacs2019mcf,kovacs2021willmore}. 

The dependence of both flow laws on the current surface carries over
to their spatial discretization. Even with fixed mesh connectivity,
vertex motion can change the element areas and the surface gradients
of the basis functions. The mass and stiffness matrices in an
evolving-surface finite element method therefore depend on the
current mesh~\cite{dziukelliott2007evolving}. A full-order solver must
account for this changing geometry throughout each trajectory, and
the work is repeated for each new initial shape. This motivates learning a solution operator that can be reused across
initial shapes for a given flow law. A learned time-stepper that
updates every mesh vertex still incurs computation and memory costs
that grow with the number of vertices. Advancing a smaller set of
Lagrangian points reduces this recurring cost and can leave room for
a wider or deeper time-stepper under a fixed resource budget.
The same reduced trajectory can then be used to reconstruct the
evolving surface on different query meshes without repeating the
temporal rollout.

Brunton and Kutz identify learning reduced representations and
approximating PDE solution operators as two directions for accelerating
PDE computations~\cite{brunton2024promising}. Geometry-aware neural
operators have extended solution maps to irregular domains and families
of shapes~\cite{li2023geofno,li2023geometry,wu2024icml-transolver}.
For geometric flows, learned phase-field models represent moving
interfaces on an ambient grid~\cite{bretin2022learning,bretin2026lightweight},
and hybrid schemes use a learned mean-curvature update within a numerical
minimization for Willmore flow~\cite{rumpf2026hybrid}.
Mesh-based learning can represent the evolving surface directly.
For example, ADPINet incorporates discrete differential operators into
a physics-informed loss and can predict motion at newly introduced mesh
vertices~\cite{ZHANG2026104051}.

The gap we address is how to predict geometric PDE evolution accurately
on explicit surfaces while advancing only a sparse set of surface points
and allowing the output mesh to be chosen independently of the rollout.
The sparse points must carry enough information about local geometry to
infer the local surface velocity, including the higher-order effects in
Willmore flow. Errors in the predicted geometry feed back into subsequent
velocity estimates. A reduced model must therefore preserve the accuracy
of the moving state over repeated updates and reconstruct detailed
deformation on a dense query mesh.

\begin{figure}
    \centering
    \includegraphics[width=0.92\linewidth]{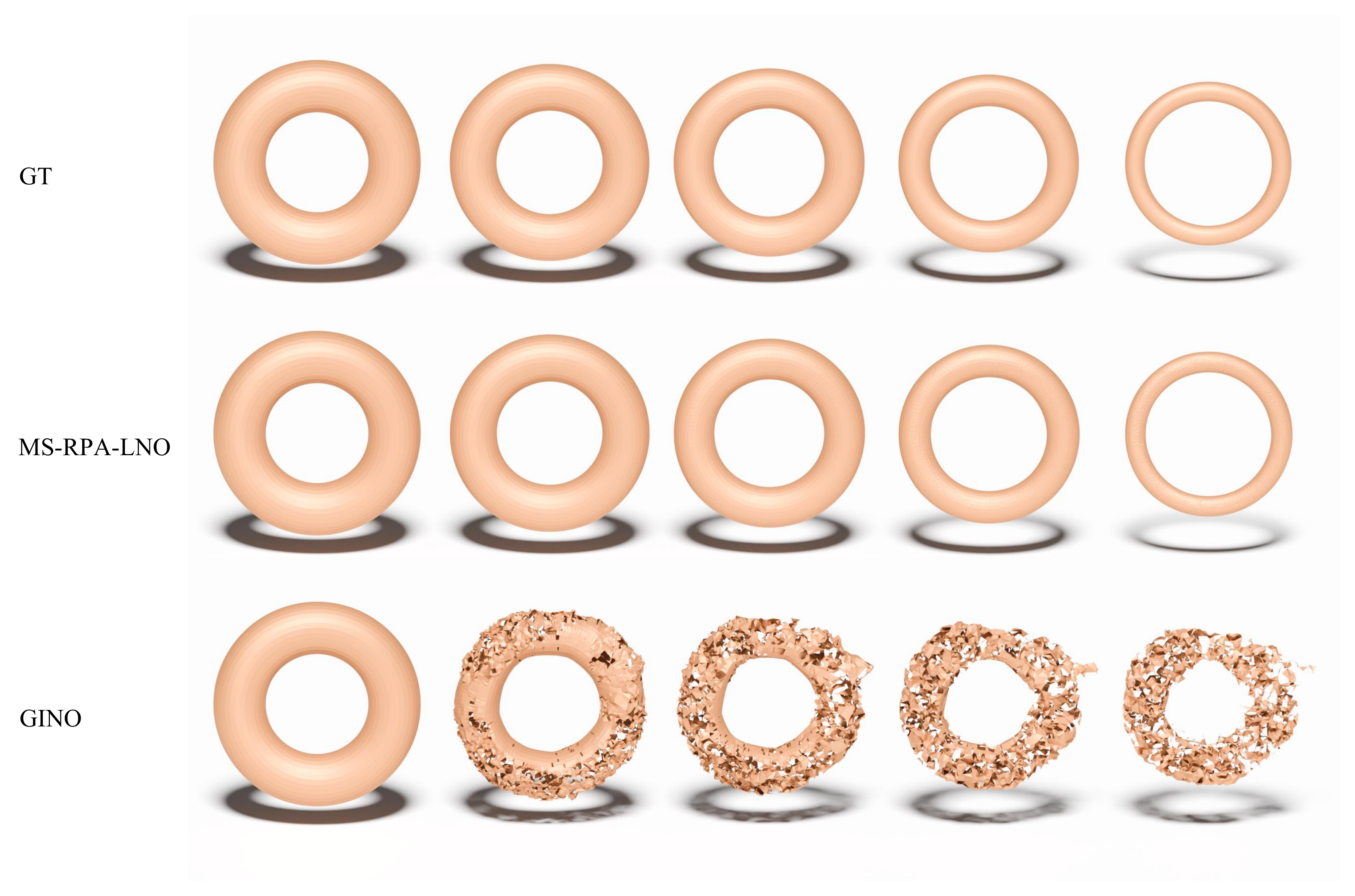}
    \caption{Mean curvature flow on a torus. From top to bottom, the rows
    show the numerical reference (GT), MS-RPA-LNO, and GINO.
    The first column shows the common initial surface at $t=0$.
    The remaining columns show, from left to right, the surfaces at
    $2.5T$ ($t=4.5\times10^{-3}$),
    $5T$ ($t=9.0\times10^{-3}$),
    $7.5T$ ($t=1.35\times10^{-2}$), and
    $10T$ ($t=1.8\times10^{-2}$), where $T$ is the duration of an MCF
    training trajectory.}
    \label{fig:intro_mcf_comparison}
\end{figure}

We propose MS-RPA-LNO, a multi-scale reduced-order Physics-Attention
Lagrangian neural operator for geometric PDE-driven surface evolution.
It learns frame-averaged velocity fields on a sparse set of moving
surface points. A geometry-aware lifting operator reconstructs the
evolving surface at different mesh resolutions from the same reduced
trajectory, decoupling temporal evolution from the output discretization. Figure~\ref{fig:intro_mcf_comparison} illustrates this design for mean
curvature flow on a torus by comparing the full-mesh predictions of
GINO~\cite{li2023geometry} with the full-mesh reconstructions obtained
from the sparse Lagrangian rollout of MS-RPA-LNO. Across the four
displayed extrapolation times, MS-RPA-LNO captures the gradual thinning
of the torus observed in the numerical reference. The GINO predictions
exhibit visible surface irregularities at these times.

The main contributions of this work are as follows.
\begin{itemize}
    \item We propose MS-RPA-LNO, a reduced-order Lagrangian neural
    operator for GPDE-driven evolution on explicit surfaces. It advances
    a sparse set of surface points by predicting and integrating blocks
    of velocity fields. A geometry-aware lifting operator reconstructs the evolving surface at different mesh resolutions from the same reduced trajectory, decoupling temporal evolution from the output discretization.

    \item We develop a multi-scale time-stepper that combines
    neighborhood encoding with Physics-Attention. Linear and harmonic
    point features represent the local geometry of the sparse samples
    and guide the aggregation of latent grid tokens into learned
    physical states. Interactions among these states allow velocity
    predictions to incorporate information from distant surface regions.

    \item We derive a conditional error bound that tracks the accumulation
    of block prediction errors and their propagation through the lifting
    operator. We evaluate the method on second-order MCF and fourth-order
    Willmore flow with the same partition of initial geometries.
    For both flows, MS-RPA-LNO achieves the lowest full-mesh
    vertex-position MSE among the evaluated methods at the final reported
    horizon on all four datasets. On the Bob surface, it computes complete
    trajectories faster than the respective numerical reference solvers.
\end{itemize}

The remainder of this paper is organized as follows. 
Section~\ref{sec:background} introduces the background of geometric PDEs and reviews related work. 
Section~\ref{sec:method} presents the proposed reduced-order Lagrangian neural operator and its error estimate. 
Section~\ref{sec:experiments} reports numerical experiments on mean curvature flow and Willmore flow. 
Finally, Section~\ref{sec:conclusion} concludes the paper and discusses future directions.

\section{Background and Related Work}
\label{sec:background}

\subsection{Geometric partial differential equations}
\label{subsec:gpde}

We describe the two geometric flows used in this work.
Both flows can be viewed as particular choices of the geometry-induced normal velocity in Eq.~\eqref{eq:intro_normal_velocity}, and they provide representative benchmarks with different orders of geometric complexity.

\paragraph{Mean curvature flow.}
A classical example is the mean curvature flow (MCF).
We define the mean curvature by
\begin{equation}
H=\frac{1}{2}(k_1+k_2),
\label{eq:mean_curvature_definition}
\end{equation}
where $k_1$ and $k_2$ are the principal curvatures, taken to be
positive on a sphere with the outward unit normal $\mathbf n$.
With this convention, mean curvature flow is given by
\begin{equation}
\frac{\partial \mathbf{x}}{\partial t}
= \Delta_{\mathcal S}\mathbf{x}
= -2H\mathbf{n}.
\label{eq:mcf}
\end{equation}
MCF is a second-order geometric flow and can be interpreted as the gradient flow of the surface area functional.
It tends to smooth the surface and is widely used in geometry processing, surface smoothing, and related evolution problems.

\paragraph{Willmore flow.}
Another important example is the Willmore flow, which is a fourth-order geometric PDE associated with the Willmore energy
\begin{equation}
\mathcal{W}(\mathcal{S})
=
\int_{\mathcal{S}} H^2\,dA.
\label{eq:willmore_energy}
\end{equation}
To fix the signs, we take the principal curvatures to be the eigenvalues
of $S=d\mathbf n$, so that $H=\tfrac12\operatorname{div}_{\mathcal S}\mathbf n$
is positive on a sphere with the outward normal. We use
$\Delta_{\mathcal S}=\operatorname{div}_{\mathcal S}\nabla_{\mathcal S}$.
With these conventions, the negative $L^2$-gradient flow of
Eq.~\eqref{eq:willmore_energy} is
\begin{equation}
\frac{\partial \mathbf{x}}{\partial t}
=
-\nabla_{L^2}\mathcal W
=
\Bigl(\Delta_{\mathcal{S}}H + 2H(H^2-K)\Bigr)\mathbf{n},
\label{eq:willmore_flow}
\end{equation}
where $K$ is the Gaussian curvature. This sign agrees with the outward-normal
formulation in~\cite{kovacs2021willmore}, after accounting for its use of
$k_1+k_2$ as mean curvature and the corresponding energy normalization.
For a smooth closed surface, Eq.~\eqref{eq:willmore_flow} satisfies
\begin{equation}
\frac{d}{dt}\mathcal W(\mathcal S(t))
=-\int_{\mathcal S(t)}
\Bigl(\Delta_{\mathcal S}H+2H(H^2-K)\Bigr)^2\,dA
\le0.
\label{eq:willmore_energy_dissipation}
\end{equation}
Compared with MCF, the Willmore flow involves higher-order geometric operators and stronger nonlinearity, and therefore poses substantially greater challenges for numerical approximation and learning-based long-horizon prediction.

In this work, MCF and Willmore flow are used as two representative geometric evolution problems to evaluate the proposed learning framework.

\subsection{Related work}
\label{subsec:related_work}

\paragraph{Learning PDE dynamics on explicit and irregular geometries.}
Learning on geometric data has progressed from finite-dimensional point-cloud and graph models to neural operators on complex domains.
PointNet~\cite{qi2017pointnet} introduced permutation-invariant learning for unordered point sets, while graph convolutional networks~\cite{kipf2017iclr-semi} enabled neighborhood-based propagation on graph-structured data.
These architectures provide natural tools for explicit representations such as point clouds and meshes, but they are primarily finite-dimensional models and typically process the complete discretized state during temporal rollout.

Neural operators instead learn mappings between function spaces and provide a more general framework for PDE approximation~\cite{kovachki2023neural}.
DeepONet~\cite{lu2021deeponet} and FNO~\cite{li2021iclr-fourier} established influential operator-learning paradigms, while subsequent models extended operator learning to irregular discretizations and complex geometries.
GNO~\cite{li2020neural} uses graph-based kernel integration, Geo-FNO~\cite{li2023geofno} introduces learned geometric deformations for general domains, and GINO~\cite{li2023geometry} combines geometric graph transforms with Fourier operators for large-scale three-dimensional PDEs.
Optimal-transport-based operator learning uses a geometry-specific map to
a reference space and has been applied to aerodynamic quantities
on vehicle surfaces~\cite{li2025geometricot}.
GNOT~\cite{hao2023gnot} uses attention to handle irregular discretizations
and heterogeneous inputs, and Transolver~\cite{wu2024icml-transolver}
aggregates spatial samples into learnable physical states through
Physics-Attention.
MeshGraphNets~\cite{pfaff2021learning} uses graph message passing for
autoregressive simulation on deforming meshes and can adapt the mesh
during rollout. For geometric flows, we investigate how to advance a
sparse set of surface points and reconstruct the evolving surface on
multiple output meshes from the same trajectory.

\paragraph{Reduced-order modeling and learned reduced dynamics.}
Reduced-order modeling provides a complementary strategy by evolving compact states independently of the full-order discretization.
Proper orthogonal decomposition~\cite{berkooz1993proper} and reduced-basis methods~\cite{hesthaven2022reduced} construct low-dimensional trial spaces, while hyper-reduction techniques such as DEIM~\cite{chaturantabut2010nonlinear} reduce the online cost of nonlinear operators.
These approaches establish the classical paradigm of explicitly advancing a reduced state and reconstructing the corresponding full-order solution.
Their effectiveness, however, may deteriorate for strongly nonlinear or geometrically varying solution manifolds, and projection-based formulations are often intrusive.

A related difficulty is reduced-order closure: unresolved or truncated
degrees of freedom can influence the evolution of the retained variables,
motivating closure modeling and data-enhanced error estimation in reduced
dynamical systems~\cite{pan2018closure,chellappa2024closure}. Recent work therefore extends ROMs through nonlinear manifolds, data-driven dynamics, and continuous neural representations.
Deep autoencoder-based ROMs construct nonlinear trial manifolds~\cite{lee2020model}, while non-intrusive and data-driven approaches learn reduced evolution directly from simulation data~\cite{peherstorfer2015dynamic,guo2019data}.
CROM~\cite{chen2023crom} uses implicit neural representations to describe continuous physical fields on low-dimensional neural manifolds, and INR-based ROMs~\cite{wen2023reduced} combine continuously queryable representations with learned reduced dynamics.
These developments substantially improve the flexibility of classical ROMs, but evolving explicit surfaces introduce an additional challenge: the geometry is simultaneously the representation and the unknown state.
Sparse reduction may discard curvature-sensitive and multiscale geometric information required for subsequent motion, while reconstruction must recover a moving explicit surface rather than merely decode a field on a prescribed domain.

\paragraph{Numerical and learning-based geometric surface evolution.}
Geometric flows have traditionally been computed through explicit parametric and implicit Eulerian formulations.
Parametric finite-element and evolving-surface methods directly advance surface discretizations and geometric differential operators~\cite{deckelnick2005computation,dziuk2013finite}.
Level-set methods embed the moving interface into an ambient field~\cite{osher1988fronts}.
Dedicated parametric and discrete schemes have also been developed for higher-order Willmore-type evolution~\cite{barrett2008parametric,bobenko2005discrete}.
Learning-based methods also use implicit and explicit representations.
Phase-field neural operators have been developed for mean curvature
flow~\cite{bretin2022learning} and Willmore flow~\cite{bretin2026lightweight}.
Rumpf et al.~\cite{rumpf2026hybrid} combine a learned phase-field
approximation of mean curvature flow with a minimizing-movement scheme
for Willmore flow. Neural Implicit Surface Evolution~\cite{novello2023neural}
models dynamic implicit surfaces, and MS-IUFFNO~\cite{liu2025ms} learns
GPDE evolution after converting input surfaces into signed-distance fields.
These approaches track the interface through a scalar field. On explicit
surfaces, ADPINet~\cite{ZHANG2026104051} uses discrete geometric operators
to impose the flow law during training on triangular meshes.

For the geometric flows considered here, the evolving surface is itself
the domain on which the velocity is defined. A reduced model must
therefore infer the motion from sparsely sampled geometry and
reconstruct the evolving surface on a full-order query mesh.

\section{Method}
\label{sec:method}

\begin{figure}
  \centering
  \includegraphics[
    width=0.9\linewidth,
    keepaspectratio
  ]{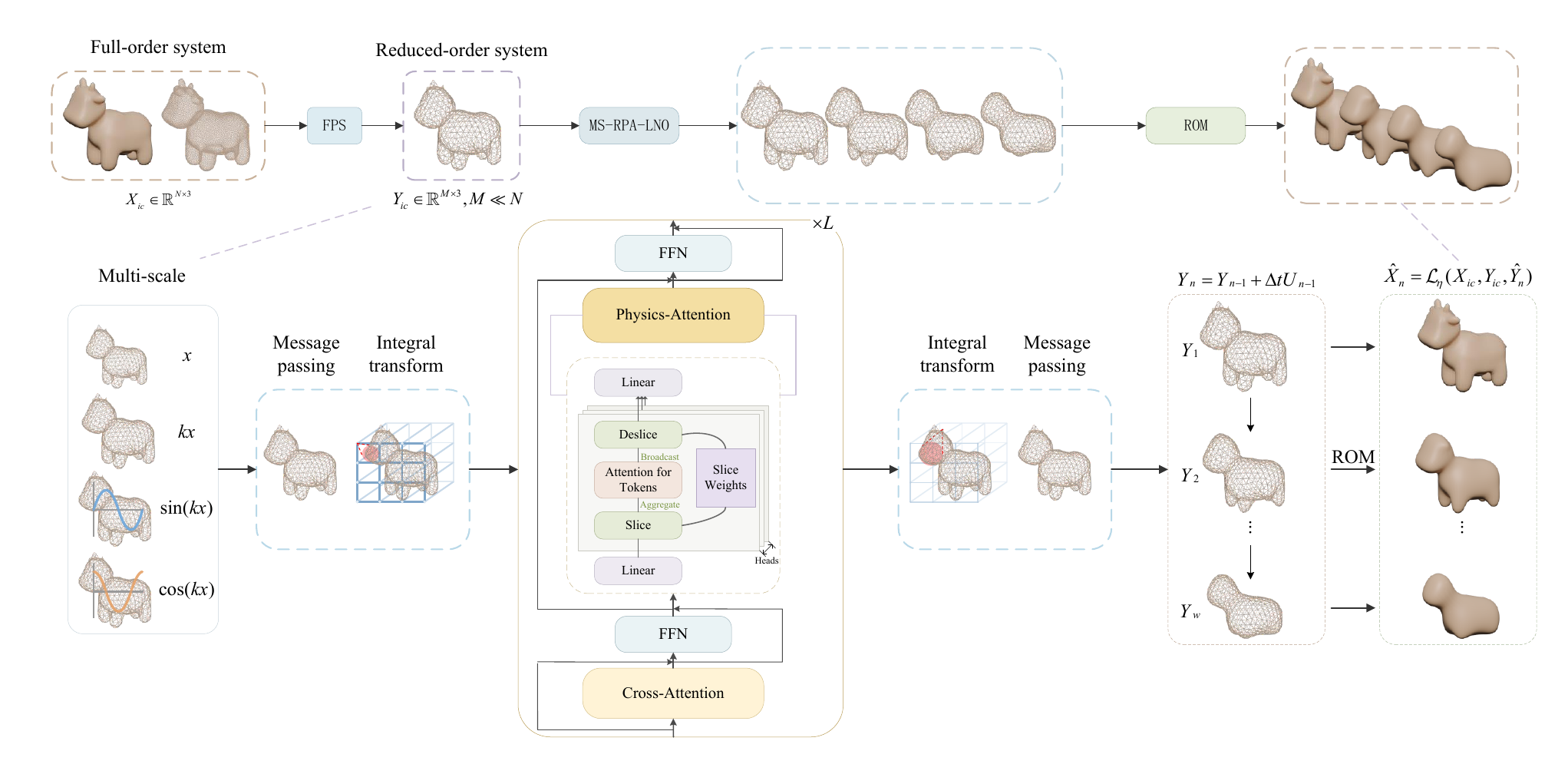}
  \caption{
  MS-RPA-LNO for surface evolution. The upper row shows the reduced
  rollout between farthest point sampling (FPS) and neural lifting
  (the block labeled ROM). The lower row shows one time-stepper
  evaluation and the lifting of the resulting $w$ reduced states.
  }
  \label{fig:framework}
\end{figure}

We formulate GPDE-driven surface evolution as the prediction of
Lagrangian velocities on a sparse set of moving surface points.
Figure~\ref{fig:framework} traces the computation from the initial mesh
to the full-order surface sequence. The time-stepper integrates the predicted velocities of
$M$ vertices selected on the initial mesh. At each output time, the
lifting operator uses the initial and predicted sample positions
to estimate the displacement of each vertex on a target mesh. Only this
last operation depends on the choice of output mesh, so several
discretizations of the initial surface can share one reduced rollout.

\subsection{Lagrangian velocity formulation of geometric flows}
\label{subsec:lagrangian}

Let $\mathcal{S}(t)\subset\mathbb{R}^{3}$ denote an evolving surface.
For the geometric flows considered here, the current surface determines
the normal velocity through the law
\begin{equation}
V_n(\mathbf{x},t)
=
\mathcal{G}[\mathcal{S}(t)](\mathbf{x}),
\qquad
\mathbf{x}\in\mathcal{S}(t),
\label{eq:geometric_normal_velocity}
\end{equation}
where $\mathcal{G}$ is a geometry-dependent operator involving curvature quantities and intrinsic surface differential operators.
For example, mean curvature flow is governed by $V_n=-2H$, whereas Willmore flow additionally involves higher-order terms such as $\Delta_{\mathcal S}H$ and $H(H^2-K)$.

To express this geometry-induced evolution in trajectory form, we introduce a surface motion map
\begin{equation}
\chi_t:
\mathcal{S}(0)
\rightarrow
\mathcal{S}(t),
\qquad
\mathbf{x}(\boldsymbol{\xi},t)
=
\chi_t(\boldsymbol{\xi}),
\label{eq:surface_motion_map}
\end{equation}
where $\boldsymbol{\xi}\in\mathcal{S}(0)$ is a fixed reference label.
Once a consistent surface parameterization or point correspondence is chosen, following each reference label through time gives a Lagrangian material-coordinate description of the evolving surface.
The corresponding Lagrangian velocity is defined by
\begin{equation}
\mathbf{v}_{L}(\boldsymbol{\xi},t)
=
\frac{\partial\chi_t(\boldsymbol{\xi})}{\partial t}
=
\frac{d\mathbf{x}(\boldsymbol{\xi},t)}{dt}.
\label{eq:lagrangian_material_velocity}
\end{equation}
The associated surface velocity is constrained by the geometric flow through
\begin{equation}
\mathbf{v}_{L}(\boldsymbol{\xi},t)
\cdot
\mathbf{n}
\bigl(
\mathbf{x}(\boldsymbol{\xi},t),t
\bigr)
=
\mathcal{G}[\mathcal{S}(t)]
\bigl(
\mathbf{x}(\boldsymbol{\xi},t)
\bigr).
\label{eq:lagrangian_velocity_constraint}
\end{equation}
Therefore, the GPDE-driven surface evolution admits the trajectory-based Lagrangian representation
\begin{equation}
\frac{d\mathbf{x}(\boldsymbol{\xi},t)}{dt}
=
\mathbf{v}_{L}(\boldsymbol{\xi},t),
\qquad
\mathcal{S}(t)
=
\chi_t\bigl(\mathcal{S}(0)\bigr),
\label{eq:lagrangian_velocity_system}
\end{equation}
The flow law fixes the normal component of the velocity. The point correspondence in the reference discretization specifies the trajectories used for supervision.
Here, the term Lagrangian refers to a material-coordinate, trajectory-based representation of the evolving surface rather than to a classical Euler--Lagrange mechanical system.

After spatial discretization, the explicit surface configuration is represented by
\[
\mathbf{X}(t)
=
[
\mathbf{x}_1(t),
\ldots,
\mathbf{x}_N(t)
]^\top
\in
\mathbb{R}^{N\times 3}.
\]
Under the chosen discretization and point correspondence, the Lagrangian surface evolution takes the first-order velocity-driven form
\begin{equation}
\frac{d\mathbf{X}(t)}{dt}
=
\mathbf{V}(t),
\qquad
\mathbf{V}(t)
=
\mathcal{F}_{\mathrm d}
\bigl(
\mathbf{X}(t)
\bigr),
\label{eq:discrete_velocity_lagrangian_system}
\end{equation}
where $\mathcal{F}_{\mathrm d}$ denotes the discrete geometry-induced evolution operator.
Equation~\eqref{eq:discrete_velocity_lagrangian_system} shows that the natural evolution variable of the discretized GPDE is the surface velocity: the current surface configuration determines its instantaneous motion, while future positions are obtained by integrating this velocity field.

For reference snapshots stored at $t_n$ and $t_{n+1}$, define the frame-averaged velocity target by
\begin{equation}
\mathbf{V}^{n}
=
\frac{
\mathbf{X}^{n+1}
-
\mathbf{X}^{n}
}{
\Delta t_n
}
\approx
\mathcal{F}_{\mathrm d}
\bigl(
\mathbf{X}^{n}
\bigr),
\qquad
\Delta t_n=t_{n+1}-t_n.
\label{eq:full_velocity_target}
\end{equation}
The corresponding update between saved frames is
\begin{equation}
\mathbf{X}^{n+1}
=
\mathbf{X}^{n}
+
\Delta t_n\,\mathbf{V}^{n}.
\label{eq:full_velocity_update}
\end{equation}

Equations~\eqref{eq:discrete_velocity_lagrangian_system}--\eqref{eq:full_velocity_update} provide the main motivation for predicting velocities rather than directly regressing future positions.
Velocity prediction approximates the local-in-time evolution law
$\mathcal{F}_{\mathrm d}$,
whereas direct position regression approximates a finite-horizon flow map
\[
\mathbf{X}^{n}
\mapsto
\mathbf{X}^{n+w},
\]
which combines the instantaneous geometry-induced motion with its accumulated effect over the prediction horizon.
The velocity formulation therefore separates learning of the geometric evolution law from construction of the trajectory.

\subsection{Reduced-order neural lifting}
\label{subsec:rom}

The reduced time-stepper advances only a sparse set of sampled surface points, but the desired output is a full-order explicit surface. 
The role of the neural lifting module is to reconstruct the full-order surface state from the predicted reduced-order evolution. 
This module decouples temporal prediction from spatial reconstruction: the time-stepper operates on $M$ sampled points, while the lifting operator evaluates the evolved surface on $N$ full-order query points.

Let $\mathbf X_{ic}\in\mathbb{R}^{N\times 3}$ denote the full-order initial surface, and let 
$\mathbf Y_{ic}=\mathbf P_{\mathcal I}\mathbf X_{ic}\in\mathbb{R}^{M\times 3}$ denote its sampled reduced counterpart. 
Given the predicted reduced target state $\widehat{\mathbf Y}_{f}\in\mathbb{R}^{M\times 3}$, the lifting module reconstructs the full-order target surface $\widehat{\mathbf X}_{f}\in\mathbb{R}^{N\times 3}$:
\begin{equation}
\mathcal L_{\eta}:
\left(
\mathbf X_{ic},
\mathbf Y_{ic},
\widehat{\mathbf Y}_{f}
\right)
\mapsto
\widehat{\mathbf X}_{f},
\label{eq:rom_operator}
\end{equation}
where $\eta$ denotes the parameters of the lifting module. 
Here, $\mathbf X_{ic}$ provides the full-order query discretization, $\mathbf Y_{ic}$ provides the reduced initial source points, and $\widehat{\mathbf Y}_{f}$ provides the predicted reduced evolved state.

The lifting module reconstructs the target surface by predicting a displacement relative to the initial query coordinates. The initial reduced coordinates and the corresponding reduced target coordinates provide the source information:
\begin{equation}
\widehat{\mathbf X}_{f}
=
\mathbf X_{ic}
+
\Delta_{\eta}
\left(
\mathbf X_{ic},
\mathbf Y_{ic},
\widehat{\mathbf Y}_{f}
\right),
\label{eq:residual_lifting}
\end{equation}
where $\Delta_{\eta}$ predicts the full-order displacement.
The paired reduced states $(\mathbf Y_{ic},\widehat{\mathbf Y}_{f})$ describe the sampled surface evolution, while $\mathbf X_{ic}$ specifies the reference geometry for reconstruction.

We implement $\Delta_{\eta}$ using a localized graph neural operator transform~\cite{li2020neural,li2023geometry}.
Let $\mathbf x_i$ and $\mathbf y_j$ denote the initial full-order query and reduced source coordinates, respectively, and set $\mathbf q_j=\widehat{\mathbf y}_{f,j}$.
The neighborhoods are determined by the initial source and query geometry:
\[
\mathcal N_i
=
\left\{j:\|\mathbf x_i-\mathbf y_j\|_2\le r_{\mathrm{lift}}\right\},
\qquad
n_i=|\mathcal N_i|.
\]
The localized transform averages the kernel contributions over the neighborhood,
\begin{equation}
\mathcal G_{\eta}[\mathbf q](\mathbf x_i)
=
\frac{1}{n_i}
\sum_{j\in\mathcal N_i}
\kappa_{\eta}
\left(\mathbf y_j,\mathbf x_i,\mathbf q_j\right).
\label{eq:rom_gno_transform}
\end{equation}
The shared kernel $\kappa_{\eta}$ takes the concatenated initial source coordinates, initial query coordinates, and reduced target coordinates as inputs and produces a three-dimensional displacement contribution.
Arithmetic averaging over the neighborhood gives the predicted displacement at each query point.

Evaluating this transform at all full-order query vertices gives
\begin{equation}
\widehat{\mathbf X}_{f}
=
\mathbf X_{ic}
+
\mathcal G_{\eta}[\mathbf q](\mathbf X_{ic}).
\label{eq:rom_full_reconstruction}
\end{equation}
The residual construction retains the initial query geometry as the reference surface and learns the deformation induced by the reduced trajectory.

The shared local kernel provides a geometry-dependent reconstruction map from reduced surface states to full-order displacements.
The same predicted reduced trajectory can be evaluated on different initial query discretizations, enabling resolution-adaptive reconstruction without repeating the temporal rollout.

\subsection{Physics-Attention-enhanced Lagrangian time-stepper}
\label{subsec:timestepper}

To supply the reduced positions required by the lifting operator, the
time-stepper maps the current sampled coordinates
$\mathbf{Y}^n\in\mathbb{R}^{M\times 3}$ to a block of $w$ frame-averaged
velocity fields in standardized coordinates,
\begin{equation}
\widehat{\mathbf Z}_{[w]}^{\,n}
=
\Phi_\theta(\mathbf Y^n)
\in\mathbb R^{M\times3w},
\label{eq:timestepper_multistep_output}
\end{equation}
one for each interval from $[t_n,t_{n+1}]$ to $[t_{n+w-1},t_{n+w}]$.
Inverse standardization gives the frame-averaged velocities
$\widehat{\mathbf U}^{h}$. The time-stepper multiplies each velocity by
its frame interval $\Delta t_h$ and accumulates the resulting increments
from $\mathbf Y^n$, as detailed in Section~\ref{subsec:loss}. The resulting
configuration at $t_{n+w}$ starts the next block.

The normal velocity in MCF depends on mean curvature, and Willmore flow
also involves its surface derivatives. The time-stepper must infer the
resulting motion from the geometry of sparsely sampled neighborhoods.
By retaining the original point features alongside scaled and harmonic
components, the encoder can use both relative positions and the variation
of harmonic features across each neighborhood. The encoder transfers
these neighborhood features to a Cartesian latent grid. In
Physics-Attention, the grid features determine each token's weights over
a fixed number of physical slices and supply the values pooled within
each slice. The decoder maps the updated grid features back to the
sampled points for velocity prediction.

\paragraph{Multi-scale feature embedding.}
Before aggregating over neighborhoods, we augment each point feature
with a scaled component and a sine--cosine pair.
Let $\mathbf{z}_i^n$ denote the input feature of the $i$-th reduced point at time step $n$, and let $z$ be one scalar component of $\mathbf{z}_i^n$. 
We define
\begin{equation}
\Phi_{\mathrm{rad}}(z)=kz,
\qquad
\Phi_{\mathrm{fourier}}(z)
=
\left[
\sin(kz),\,
\cos(kz)
\right]^{\top},
\label{eq:mscale_rad_fourier}
\end{equation}
and use the hybrid embedding
\begin{equation}
\Phi_{\mathrm{ms}}(z)
=
\left[
z,\,
kz,\,
\sin(kz),\,
\cos(kz)
\right]^{\top}.
\label{eq:mscale_hybrid}
\end{equation}
For vector-valued point features, this mapping is applied component-wise and the resulting features are concatenated. 
The two linear components retain the input value and its rescaling,
while the sine and cosine encode its phase at the same prescribed
frequency $k$.

\paragraph{Geometry-aware encoder and decoder.}
After feature embedding, the reduced surface is still an irregular graph of sampled Lagrangian points. 
The time-stepper must preserve local neighborhood information while also transferring the reduced graph features into a latent space suitable for global interaction modeling. 
We therefore use a geometry-aware encoder--decoder interface composed of local message passing and graph neural operator transforms.

The message-passing operator aggregates local neighborhood information on the reduced radius graph. 
For a node feature $v_i$ defined at point $x_i$, we write
\begin{equation}
\mathbf{m}_i
=
\sum_{j\in\mathcal{N}_r(i)}
\phi_\theta
\left(
v_i,v_j,e_{ij}
\right)\omega_{ij},
\qquad
\mathrm{MP}_\theta[v](x_i)
=
\psi_\theta
\left(
v_i,\mathbf{m}_i
\right).
\label{eq:mp_operator}
\end{equation}
where $\mathcal{N}_r(i)$ is the radius-$r$ neighborhood of $x_i$, $e_{ij}$ encodes the relative geometric relation between neighboring points, $\omega_{ij}$ is an aggregation weight, and $\phi_\theta$ and $\psi_\theta$ are learnable nonlinear maps. 
This local aggregation provides the encoder with neighborhood-dependent geometric information, which is necessary for curvature-sensitive velocity prediction.

The graph neural operator (GNO) transform provides a flexible mapping between the irregular reduced graph and a latent query set. 
For an input feature function $v$ defined on reduced surface points, the continuous and discrete forms are
\begin{equation}
\begin{aligned}
\mathrm{GNO}_{\theta}[v](x)
&=
\int_{B_r(x)}
\kappa_{\theta}(x,y,v(y))\,dy,\\
\mathrm{GNO}_{\theta}[v](x_i)
&\approx
\sum_{y_j\in B_r(x_i)}
\kappa_{\theta}(x_i,y_j,v(y_j))\,\omega_j.
\end{aligned}
\label{eq:gno_operator}
\end{equation}
Unlike standard message passing, the query point in the GNO transform does not need to coincide with the input discretization. 
This allows reduced surface features to be transferred to latent tokens and then mapped back to the reduced graph after processing.

The encoder and decoder are written as
\begin{equation}
\mathcal{E}_{\theta}
=
\mathrm{GNO}^{E}_{\theta}
\circ
\mathrm{MP}^{E}_{\theta},
\qquad
\mathcal{D}_{\theta}
=
\mathrm{MP}^{D}_{\theta}
\circ
\mathrm{GNO}^{D}_{\theta}.
\label{eq:encoder_decoder}
\end{equation}
The encoder first captures local geometric interactions on the reduced graph and then maps the encoded features to the latent representation. 
The decoder performs the reverse transfer: it maps the processed latent features back to reduced surface points and refines the resulting point-wise features. 
This interface serves as the geometric bridge between sparse Lagrangian samples and the latent processor.

\paragraph{Physics-Attention-enhanced latent processor.}
Spatially separated regions with similar geometry can exhibit similar
local motion. The Physics-Attention Transformer block lets their latent
tokens contribute to shared physical states and computes attention among
those states.

Let $\mathbf{Z}^{0}\in\mathbb{R}^{P\times C}$ denote the latent features produced by the encoder, where $P$ is the number of latent tokens and $C$ is the feature dimension. 
The latent processor consists of $L$ stacked blocks:
\begin{equation}
\mathbf{Z}^{L}
=
\mathcal{P}_{\theta}(\mathbf{Z}^{0})
=
\mathcal{B}_{L-1}\circ\cdots\circ\mathcal{B}_{0}(\mathbf{Z}^{0}).
\label{eq:latent_processor_stack}
\end{equation}
For the $\ell$-th block, let $\mathbf Z^{\ell}\in\mathbb R^{P\times C}$ denote the current latent features.
Let $\{\mathbf c_p\}_{p=1}^{P}$ be the fixed Cartesian latent-grid coordinates and define their learned embeddings by $\mathbf E_p=e_{\theta}(\mathbf c_p)$, with $\mathbf E\in\mathbb R^{P\times C}$.
For a given grid and trained model, these coordinate embeddings are shared across surfaces and time steps.

Each block combines the current latent features with the embedded grid coordinates through cross-attention:
\begin{equation}
\overline{\mathbf Z}^{\ell}
=
\mathbf Z^{\ell}
+
\operatorname{CrossAttn}
\left(
\operatorname{LN}(\mathbf Z^{\ell}),
\operatorname{LN}^{\ell}_{\mathrm{grid}}(\mathbf E)
\right).
\label{eq:cross_attention_update}
\end{equation}
The geometry-dependent latent features supply the queries, and the normalized grid-coordinate embeddings supply the keys and values.
The current reduced surface enters through the geometric encoder, which constructs the latent features used by the processor.
A point-wise feed-forward refinement is then applied:
\begin{equation}
\widehat{\mathbf{Z}}^{\ell}
=
\overline{\mathbf{Z}}^{\ell}
+
\operatorname{FFN}_{1}
\left(
\operatorname{LN}(\overline{\mathbf{Z}}^{\ell})
\right).
\label{eq:ffn1_update}
\end{equation}

Physics-Attention is then applied to the normalized latent features
\[
\mathbf{F}^{\ell}
=
\operatorname{LN}(\widehat{\mathbf{Z}}^{\ell})
=
\{\mathbf{f}^{\ell}_{i}\}_{i=1}^{P}
\in\mathbb{R}^{P\times C}.
\]
Each latent token is softly assigned to $S$ learnable physical slices:
\begin{equation}
\mathbf{a}_{i}
=
\operatorname{softmax}
\left(
\operatorname{Project}_{\theta}(\mathbf{f}^{\ell}_{i})
\right)
\in\mathbb{R}^{S},
\qquad
\sum_{s=1}^{S}a_{i,s}=1.
\label{eq:slice_assignment}
\end{equation}
The coefficient $a_{i,s}$ measures how strongly the $i$-th latent token belongs to the $s$-th physical slice. 
Thus, tokens with similar geometric or dynamic characteristics can be grouped into a common physical state even if they are not spatially adjacent.

For each physical slice, a physics-aware token is obtained by weighted aggregation:
\begin{equation}
\mathbf{r}_{s}
=
\frac{
\sum_{i=1}^{P}a_{i,s}\mathbf{f}^{\ell}_{i}
}{
\sum_{i=1}^{P}a_{i,s}+\varepsilon
},
\qquad
s=1,\ldots,S,
\label{eq:physics_token}
\end{equation}
where $\varepsilon$ is a small constant for numerical stability. 
Let $\mathbf{R}=[\mathbf{r}_{1},\ldots,\mathbf{r}_{S}]^{\top}\in\mathbb{R}^{S\times C}$ be the matrix of physics-aware tokens. 
Self-attention is performed in this physical-state space:
\begin{equation}
\mathbf{R}^{\prime}
=
\operatorname{Attn}(\mathbf{R}).
\label{eq:physics_state_attention}
\end{equation}
The updated physical states are mapped back to latent tokens using the same slice weights:
\begin{equation}
\operatorname{PhysAttn}(\mathbf{F}^{\ell})_{i}
=
\sum_{s=1}^{S}
a_{i,s}\mathbf{r}^{\prime}_{s},
\qquad
i=1,\ldots,P.
\label{eq:deslice_update}
\end{equation}
The Physics-Attention update and the final feed-forward update are
\begin{equation}
\begin{aligned}
\widetilde{\mathbf{Z}}^{\ell}
&=
\widehat{\mathbf{Z}}^{\ell}
+
\operatorname{PhysAttn}(\mathbf{F}^{\ell}),\\
\mathbf{Z}^{\ell+1}
&=
\widetilde{\mathbf{Z}}^{\ell}
+
\operatorname{FFN}_{2}
\left(
\operatorname{LN}(\widetilde{\mathbf{Z}}^{\ell})
\right).
\end{aligned}
\label{eq:physattn_block_output}
\end{equation}

Cross-attention combines the geometry-dependent latent representation with embeddings of the fixed latent-grid coordinates.
Physics-Attention then organizes the updated features into learnable physical states and models their interactions.
Together, these operations process the encoded surface information within the latent representation.
The processed latent features are then decoded back to reduced velocity fields, which are integrated to produce the reduced Lagrangian trajectory.

\subsection{Loss function}
\label{subsec:loss}

The lifting loss measures position error at full-order vertices. The
time-stepper loss measures errors in frame-averaged velocities and in the
positions obtained by integrating them over a prediction block.

\paragraph{ROM reconstruction loss.}
Let $\widehat{\mathbf X}_{f}$ be the full-order positions predicted by
the lifting operator in Eq.~\eqref{eq:rom_operator} and $\mathbf X_f$
the corresponding reference positions. The reconstruction loss is
\begin{equation}
\mathcal{L}_{\mathrm{rom}}(\eta)
=
\frac{1}{3N}
\sum_{i=1}^{N}
\left\|
\widehat{\mathbf{x}}_{f,i}
-
\mathbf{x}_{f,i}
\right\|_2^2,
\label{eq:rom_loss}
\end{equation}
where $\widehat{\mathbf{x}}_{f,i}$ and $\mathbf{x}_{f,i}$ are the reconstructed and ground-truth coordinates of the $i$-th full-order vertex, respectively. 
The loss is averaged over all three coordinate components and all query vertices.
This loss trains the lifting module to recover full-resolution geometric details from sparse reduced-order surface states.

\paragraph{Reduced-order time-stepper loss.}
Let $\mathbf U_{[w]}^{\,n}\in\mathbb R^{M\times3w}$ be the reference
block of frame-averaged Lagrangian velocities, obtained by concatenating
$\mathbf U^h=(\mathbf Y^{h+1}-\mathbf Y^h)/\Delta t_h$ for
$h=n,\ldots,n+w-1$. Each row contains the $w$ three-dimensional
velocities of one sampled point. We standardize each velocity component
using
\begin{equation}
\mathcal S_{\mathrm v}(\mathbf U)
=
(\mathbf U-\boldsymbol\mu_{\mathrm v})
\oslash\boldsymbol\sigma_{\mathrm v},
\end{equation}
where $\boldsymbol\mu_{\mathrm v}$ and $\boldsymbol\sigma_{\mathrm v}$ are
the mean and standard deviation of the training velocities, broadcast
over the points and frame intervals. The velocity-sequence loss compares
the model output in Eq.~\eqref{eq:timestepper_multistep_output} with the
standardized reference block,
\begin{equation}
\mathcal L_{\mathrm{vel}}
=
\frac{1}{3Mw}
\left\|
\widehat{\mathbf Z}_{[w]}^{\,n}
-
\mathcal S_{\mathrm v}\!\left(\mathbf U_{[w]}^{\,n}\right)
\right\|_F^2.
\end{equation}

Applying $\mathcal S_{\mathrm v}^{-1}$ to $\widehat{\mathbf Z}_{[w]}^{\,n}$
gives the frame-averaged velocities $\widehat{\mathbf U}^h$ in surface
coordinates per unit time. We recover the position at each offset $s$
by integrating from the current reduced state,
\begin{equation}
\widehat{\mathbf Y}^{n+s}
=
\mathbf Y^n+\sum_{j=0}^{s-1}\Delta t_{n+j}\,\widehat{\mathbf U}^{n+j},
\qquad 1\le s\le w.
\end{equation}
Its loss is evaluated in the surface-coordinate space:
\begin{equation}
\mathcal L_{\mathrm{pos}}
=
\frac{1}{3Mw}
\left\|
\widehat{\mathbf Y}_{[w]}^{\,n}
-
\mathbf Y_{[w]}^{\,n}
\right\|_F^2,
\end{equation}
where $\widehat{\mathbf Y}_{[w]}^{\,n}$ and $\mathbf Y_{[w]}^{\,n}\in\mathbb R^{M\times3w}$ are the predicted and reference position sequences.
The time-stepper is trained with
\begin{equation}
\mathcal L_{\mathrm{ts}}(\theta)
=
\mathcal L_{\mathrm{vel}}
+
\alpha\,\mathcal L_{\mathrm{pos}},
\qquad \alpha=10^5.
\label{eq:ts_loss_seq}
\end{equation}
Both terms are averaged over the point, temporal, and coordinate dimensions.
All velocity-based temporal predictors use the same loss weights. The weight $\alpha=10^5$ accounts for the scale difference between the
velocity loss in standardized space and the position loss in
surface-coordinate space, balancing their contributions to the total loss.

\subsection{Reduced-order error estimate}
\label{subsec:rom_error_decomposition}

One evaluation of the time-stepper advances the sampled surface by $w$ frame
intervals, with $w=10$ in the main experiments. An error at the end of a block changes the input to the
next evaluation. Within a block, all predicted velocities depend on the
same starting configuration.

Let $\mathbf X^n$ be the numerical reference at the stored time $t_n$,
$\mathbf Y^n=\mathbf P_{\mathcal I}\mathbf X^n$ its restriction to the
sampled points, and $\widehat{\mathbf Y}^n$ the predicted reduced state.
For an array $\mathbf Z$ of $m$ points, write
$\|\mathbf Z\|_m^2=m^{-1}\sum_{i=1}^m\|\mathbf z_i\|_2^2$ and set
$e_M^n=\|\widehat{\mathbf Y}^n-\mathbf Y^n\|_M$.
With the fixed frame spacing $\Delta t_{\mathrm f}$ used for each flow,
let $\widehat{\mathbf D}_j(\mathbf y)=
\Delta t_{\mathrm f}\,\widehat{\mathbf U}_j(\mathbf y)$ be the $j$th
position increment, where $\widehat{\mathbf U}_j(\mathbf y)$ is the
frame-averaged velocity recovered by inverse standardization from a
single evaluation at $\mathbf y$. The position at offset $s$ is given by
\begin{equation}
B_s(\mathbf y)=\mathbf y+\sum_{j=1}^{s}\widehat{\mathbf D}_j(\mathbf y),
\qquad
\widehat{\mathbf Y}^{kw+s}=B_s(\widehat{\mathbf Y}^{kw}),
\quad 0\le s\le w .
\label{eq:block_prefix_map}
\end{equation}
Here $B_0$ is the identity, and $B_w$ supplies the next block's initial state.

Let $\delta_s$ bound the error of $B_s$ when initialized at a reference
block start, and let $K_s$ bound its sensitivity to a perturbation of that
starting state. Appendix~\ref{app:reduced_order_error_proof} gives the
precise conditions. Writing $\widehat{\mathbf X}^n=
\mathcal L_\eta(\mathbf X^0,\mathbf Y^0,\widehat{\mathbf Y}^n)$, the
reconstruction error after $k$ complete blocks and $s$ further frames satisfies
\begin{equation}
\|\widehat{\mathbf X}^{kw+s}-\mathbf X^{kw+s}\|_N
\le \varepsilon_{\mathrm{lift}}+
L_{\mathrm{lift}}\bigl[K_s(K_w^k e_M^0+G_k\delta_w)+\delta_s\bigr],
\qquad
G_k=\sum_{j=0}^{k-1}K_w^j,\quad G_0=0 .
\label{eq:main_error_bound}
\end{equation}
Here $\varepsilon_{\mathrm{lift}}$ bounds reconstruction error along the
sampled reference trajectory, and $L_{\mathrm{lift}}$ measures sensitivity
to the predicted reduced positions. For the exact initial samples used in
the experiments, $e_M^0=0$. The factor $G_k$ accounts for defects passed
from one block to the next. The quantity $\delta_s$ bounds the position
error at offset $s$ from a reference block start. The position-sequence loss
averages the squared errors from a reference block start over all $w$
offsets. Squaring the full-order norm on the left gives the vertex-wise
MSE in Eq.~\eqref{eq:evaluation_error}.

\section{Experiments}
\label{sec:experiments}

We evaluate second-order MCF and fourth-order Willmore flow on the same
partition of initial surfaces. For each flow, we measure how errors in
vertex positions accumulate beyond the training horizon and compare
the cost of a complete trajectory with that of the reference solver.
The MCF ablations and sampling study examine how the prediction target,
geometric encoding, latent processor, prediction window, and reduced graph affect
accuracy. A separate lifting experiment holds the reduced trajectory
fixed and varies the output mesh.

\subsection{Setup}
\label{subsec:setup}

Implementation details, including the architectural settings, optimization
parameters, and problem-specific configurations, are provided in
Appendix~\ref{app:implementation}.
In the main prediction and extrapolation experiments, we report the
vertex-wise mean squared error on the full-order mesh for every model.
In the remaining experiments, we report the reduced-order error on the
sampled Lagrangian points when neural lifting is omitted and the full-order
error on the target mesh when lifting is applied.
For a full-order prediction $\widehat{\mathbf{X}}^{h}$ and its numerical
reference $\mathbf{X}^{h}$ at time step $h$, the error is
\begin{equation}
\mathrm{Error}(h)
=
\frac{1}{N}
\sum_{i=1}^{N}
\left\|
\widehat{\mathbf{x}}_i^{h}
-
\mathbf{x}_i^{h}
\right\|_2^2,
\label{eq:evaluation_error}
\end{equation}
where $N$ is the number of full-order surface vertices, and
$\widehat{\mathbf{x}}_i^{h},\mathbf{x}_i^{h}\in\mathbb{R}^3$ denote the
predicted and reference coordinates of the $i$-th vertex, respectively.
For reduced-order evaluation, the sum and normalization use the $M$ sampled
points and their corresponding reference coordinates.

\paragraph{Baseline models.}
We compare MS-RPA-LNO with five representative baselines covering local
point-wise processing, graph propagation, geometry-aware operator learning,
and global attention modeling.
PointNet~\cite{qi2017pointnet} provides permutation-invariant point-set
processing, while GCN~\cite{kipf2017iclr-semi} represents local neighborhood
propagation through graph message passing.
GINO~\cite{li2023geometry} transfers irregular geometric data to a regular
latent grid, applies Fourier operator layers, and evaluates the solution on
the target discretization.
Transolver~\cite{wu2024icml-transolver} models nonlocal PDE interactions through
learnable physical states, whereas GINOT~\cite{liu2026ginot} combines
point-cloud sampling and local grouping with an attention-based solution
decoder.
In the main MCF and Willmore-flow comparisons, all five baselines share
the frame-averaged Lagrangian velocity target of MS-RPA-LNO. For each interval between consecutive frames, they predict
a velocity at every mesh vertex and integrate these velocities to obtain
the rollout positions. All models use the same reference trajectories, data
splits, and rollout horizons, with architecture-specific hyperparameters
tuned independently.

\subsection{Dataset and trajectory construction}
\label{subsec:dataset_generation}

SHREC~\cite{10.2312:3DOR/3DOR11/079-088} contains 600 watertight surface
meshes across 30 categories. We use 500 meshes for training and the remaining
100 (SHREC100) for validation and model selection.
We use three test sets for out-of-distribution and long-horizon evaluation.
The two independently generated parametric sets contain trajectories of
10 tori with varying inner and outer diameters (Torus10) and 10 ellipsoids
with varying semi-axis lengths (Ellipsoid10). Thingi10K25 contains
trajectories of 25 surfaces selected from Thingi10K~\cite{zhou2016thingi10k}.
MCF and Willmore flow use the same split of initial surfaces. All surfaces
are normalized to the bounding box $[-1,1]^3$ to reduce scale variation
and give the neighborhood radius a consistent meaning across samples.

For each initial surface, a flow-specific numerical solver generates a
full-order mesh trajectory
$\{\mathbf{X}^{h}\}_{h=0}^{n_w-1}$.
The numerical schemes and temporal discretizations for MCF and Willmore flow
are specified in Sections~\ref{subsec:mcf} and~\ref{subsec:willmore},
respectively.
Farthest point sampling~\cite{qi2017neurips-pointnet} is applied to the initial mesh, and the selected
indices are retained throughout the trajectory.
The resulting reduced states
$\mathbf{Y}^{h}\in\mathbb{R}^{M\times3}$ therefore track the same Lagrangian
surface points over time.
The frame-averaged velocity target is obtained from consecutive reduced states:
\begin{equation}
\mathbf{U}^{h}
=
\frac{\mathbf{Y}^{h+1}-\mathbf{Y}^{h}}{\Delta t_h},
\qquad \Delta t_h=t_{h+1}-t_h.
\label{eq:discrete_velocity}
\end{equation}
The time-stepper is supervised on these velocity sequences after
component-wise standardization. Appendix~\ref{app:implementation} describes
how the equivalent standardized targets are computed from the stored
coordinates on the fixed frame grid.

At each time-stepper evaluation, the reduced coordinates at the start of
the prediction window define the radius graph.
The node features contain the current coordinates and normalized positional
information relative to the computational domain.
For a point $\mathbf{x}$, the latter is defined as
\begin{equation}
\mathbf{d}(\mathbf{x})
=
\left[
\frac{\mathbf{x}-\mathbf{b}_{l}}{r},
\frac{\mathbf{b}_{u}-\mathbf{x}}{r}
\right],
\label{eq:boundary_distance}
\end{equation}
where $\mathbf{b}_{l}$ and $\mathbf{b}_{u}$ denote the lower and upper domain
bounds, and $r$ is the graph radius.
Edge features encode the relative displacement and Euclidean distance between
neighboring points.
These quantities provide the reduced time-stepper with local geometric
relations while preserving the Lagrangian correspondence of the sampled
trajectory.

\subsection{Mean curvature flow}
\label{subsec:mcf}

We first evaluate MS-RPA-LNO on mean curvature flow (MCF).
As a second-order geometric flow, MCF exhibits relatively smooth
surface deformation and therefore provides a suitable setting for assessing
prediction accuracy, geometric generalization, and autoregressive rollout
stability.
After spatial discretization, the reference MCF system is integrated using a
classical fourth-order Runge--Kutta scheme with $n_t=800$ internal steps of
size $\Delta t_{\mathrm{sol}}=2.25\times10^{-6}$.
The nominal frame spacing is $\Delta t_{\mathrm f}=20\Delta t_{\mathrm{sol}}
=4.5\times10^{-5}$. We use $n_w=41$ snapshots including the initial surface
and report rollout horizons in units of $T=800\Delta t_{\mathrm{sol}}
=1.8\times10^{-3}$ (40 frame intervals).
The resulting full-order trajectories are converted into reduced Lagrangian
training samples following the procedure described in
Section~\ref{subsec:dataset_generation}.

\begin{figure}
    \centering
    \includegraphics[width=0.8\linewidth, height=0.4\textheight, keepaspectratio]
    {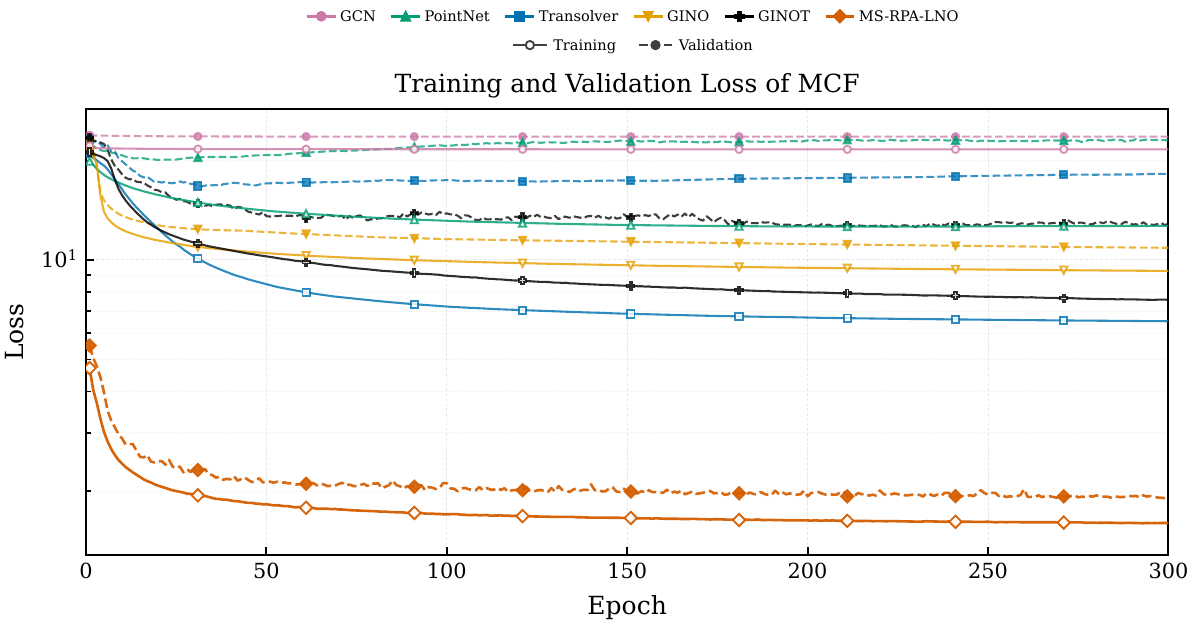}
    \caption{Time-stepper convergence for mean curvature flow.
Solid and dashed curves show the training and validation values of
$\mathcal{L}_{\mathrm{ts}}$ in Eq.~\eqref{eq:ts_loss_seq}, respectively.
The vertical axis is logarithmic. For MS-RPA-LNO, the loss is evaluated
on the sampled Lagrangian points.}
    \label{fig:convergence_MCF}
\end{figure}

\paragraph{Convergence behavior.}
Figure~\ref{fig:convergence_MCF} shows the training and validation losses
over 300 epochs for mean curvature flow. For MS-RPA-LNO, the time-stepper
loss combines errors in standardized frame-averaged velocities and
reduced point positions. Full-order errors are evaluated after neural lifting.

PointNet and Transolver show the clearest signs of overfitting. The
PointNet validation loss rebounds and plateaus well above its training
loss, while the Transolver validation loss rises after an early minimum
as training loss continues to fall. GINOT also develops a substantial
gap as its validation loss levels off. Both GCN losses remain high and
nearly constant, indicating underfitting. The GINO losses decrease
together and stabilize with a smaller gap.
MS-RPA-LNO attains the lowest training and validation losses. Both drop
sharply in the first 30 epochs, then decline gradually with a small,
stable gap late in training. This behavior is consistent with the
combined use of the Lagrangian velocity target, multi-scale encoding,
and Physics-Attention to capture surface motion across initial geometries.

\begin{figure*}
    \centering
    \includegraphics[width=\textwidth]
    {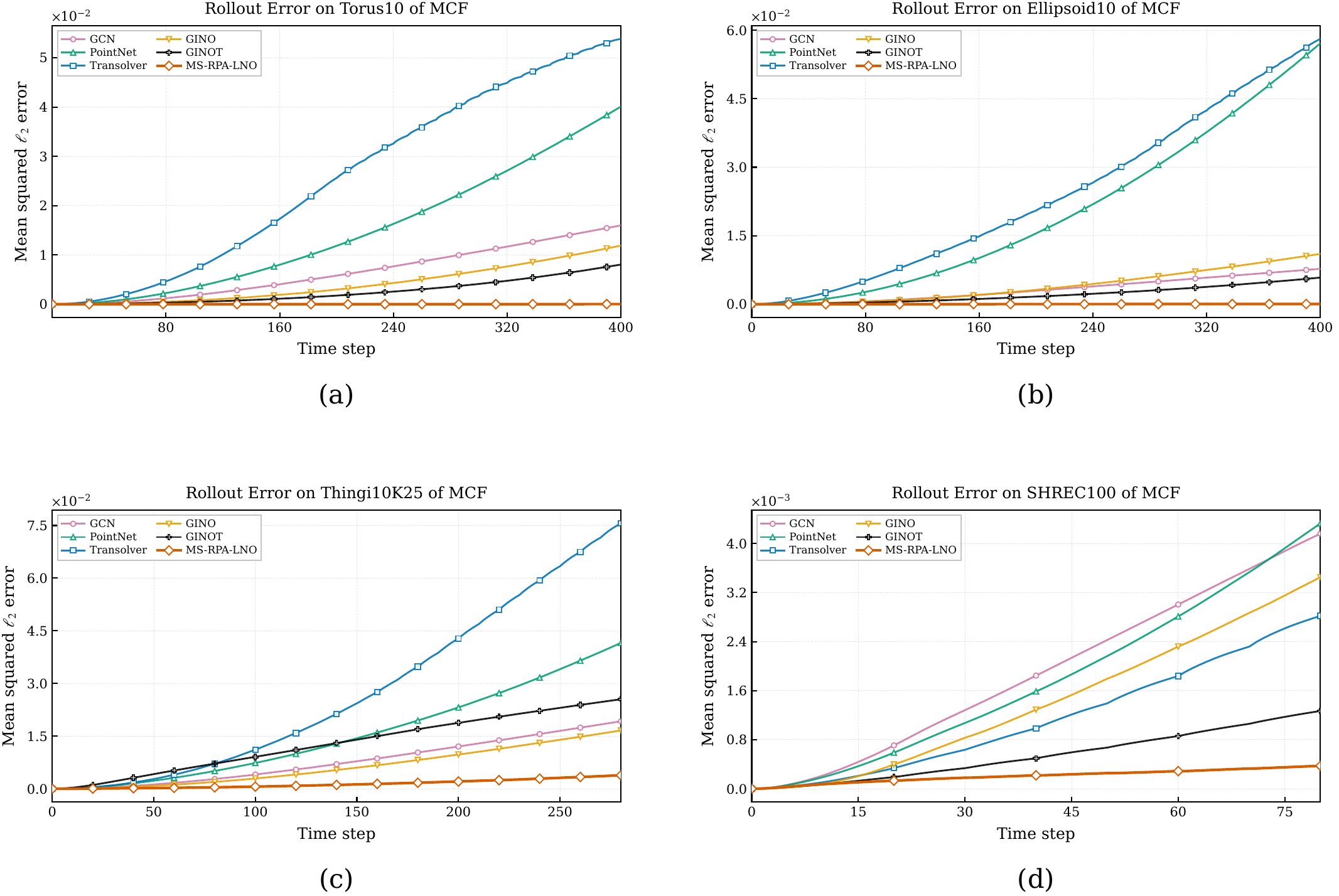}
    \caption{
    Accumulation of full-order mean-squared error during mean-curvature-flow
    rollout on
    (a) Torus10,
    (b) Ellipsoid10,
    (c) Thingi10K25, and
    (d) SHREC100.
    }
    \label{fig:mcf_error_accumulation}
\end{figure*}

\paragraph{Prediction accuracy, rollout stability, and computational efficiency.}
Table~\ref{tab:mcf_error} shows that MS-RPA-LNO achieves the lowest
full-order mean-squared error (MSE) at every reported horizon and the
smallest absolute increase from $T$ to the final horizon on each dataset.
On the two parametric test sets, its $10T$ errors are $99.7\%$ lower
on Torus10 and $99.1\%$ lower on Ellipsoid10 than those of GINOT,
the most accurate baseline on both. On Thingi10K25, Fig.~\ref{fig:mcf_error_accumulation}
shows slower error growth for MS-RPA-LNO beyond $T$. At $7T$, the MSE
in Table~\ref{tab:mcf_error} is $3.85\times10^{-3}$ for MS-RPA-LNO,
$76.8\%$ below the $1.66\times10^{-2}$ attained by GINO, the best baseline.
On the SHREC100 validation
set, the reduction at $2T$ is $70.1\%$ relative to GINOT.

\begin{table*}[t]
\caption{
Full-order mean-squared errors for MCF on three held-out test sets and
the SHREC100 validation set.
The best and second-best results are highlighted in red and blue,
respectively.
}
\label{tab:mcf_error}

\scriptsize
\renewcommand{\arraystretch}{1.05}

{%
\setlength{\tabcolsep}{1.0pt}

\begin{tabular*}{\tblwidth}
{@{\extracolsep{\fill}}l*{11}{c}@{}}
\toprule
& \multicolumn{3}{c}{Torus10}
& \multicolumn{3}{c}{Ellipsoid10}
& \multicolumn{3}{c}{Thingi10K25}
& \multicolumn{2}{c}{SHREC100} \\
\cmidrule(lr){2-4}
\cmidrule(lr){5-7}
\cmidrule(lr){8-10}
\cmidrule(lr){11-12}

Model
& $T$ & $5T$ & $10T$
& $T$ & $5T$ & $10T$
& $T$ & $5T$ & $7T$
& $T$ & $2T$ \\
\midrule

PointNet
& 5.91e-04 & 1.18e-02 & 4.01e-02
& 6.93e-04 & 1.55e-02 & 5.71e-02
& 1.55e-03 & 2.32e-02 & 4.16e-02
& 1.59e-03 & 4.33e-03 \\

GCN
& 3.34e-04 & 5.79e-03 & 1.60e-02
& 1.70e-04 & 2.93e-03 & 7.75e-03
& 8.40e-04 & 1.21e-02 & 1.92e-02
& 1.85e-03 & 4.16e-03 \\

Transolver
& 1.23e-03 & 2.56e-02 & 5.38e-02
& 1.58e-03 & 2.05e-02 & 5.81e-02
& 1.77e-03 & 4.28e-02 & 7.56e-02
& 9.86e-04 & 2.82e-03 \\

GINO
& 1.25e-04 & 2.94e-03 & 1.19e-02
& 1.65e-04 & 3.19e-03 & 1.09e-02
& \textcolor{blue}{5.86e-04}
& \textcolor{blue}{9.77e-03}
& \textcolor{blue}{1.66e-02}
& 1.29e-03 & 3.45e-03 \\

GINOT
& \textcolor{blue}{9.40e-05}
& \textcolor{blue}{1.70e-03}
& \textcolor{blue}{7.77e-03}
& \textcolor{blue}{9.73e-05}
& \textcolor{blue}{1.61e-03}
& \textcolor{blue}{5.52e-03}
& 3.13e-03 & 1.88e-02 & 2.55e-02
& \textcolor{blue}{4.93e-04}
& \textcolor{blue}{1.25e-03} \\

MS-RPA-LNO
& \textcolor{red}{2.89e-06}
& \textcolor{red}{9.67e-06}
& \textcolor{red}{2.49e-05}
& \textcolor{red}{3.65e-06}
& \textcolor{red}{1.74e-05}
& \textcolor{red}{5.23e-05}
& \textcolor{red}{1.53e-04}
& \textcolor{red}{2.06e-03}
& \textcolor{red}{3.85e-03}
& \textcolor{red}{2.19e-04}
& \textcolor{red}{3.74e-04} \\

\bottomrule
\end{tabular*}
}
\end{table*}

On Bob, MS-RPA-LNO computes the complete MCF trajectory in $1.63$~s,
a $274.1\times$ speedup over the fourth-order Runge--Kutta solver
($446.71$~s, Table~\ref{tab:mcf_runtime}). Only PointNet and GCN run
faster on Bob, and both have higher MSE at every reported horizon.

\begin{table*}[t]
\centering
\caption{Wall-clock time for mean curvature flow on the Bob mesh
(5,850 vertices) over a horizon of $10T$.
Speedup is measured relative to the fourth-order Runge--Kutta solver.}
\label{tab:mcf_runtime}

\scriptsize
\renewcommand{\arraystretch}{1.05}

{%
\setlength{\tabcolsep}{1.0pt}

\begin{tabular*}{\tblwidth}
{@{\extracolsep{\fill}}*{3}{c}@{}}
\toprule
Method & Runtime (s) & Speedup \\
\midrule

Fourth-order Runge--Kutta
& 446.71 & $1.0\times$ \\

PointNet
& 0.90 & $496.3\times$ \\

GCN
& 1.40 & $319.1\times$ \\

Transolver
& 3.79 & $117.9\times$ \\

GINO
& 1.73 & $258.2\times$ \\

GINOT
& 4.90 & $91.2\times$ \\

MS-RPA-LNO
& 1.63 & $274.1\times$ \\

\bottomrule
\end{tabular*}
}
\end{table*}

\begin{figure*}
    \centering
    \includegraphics[width=\textwidth]{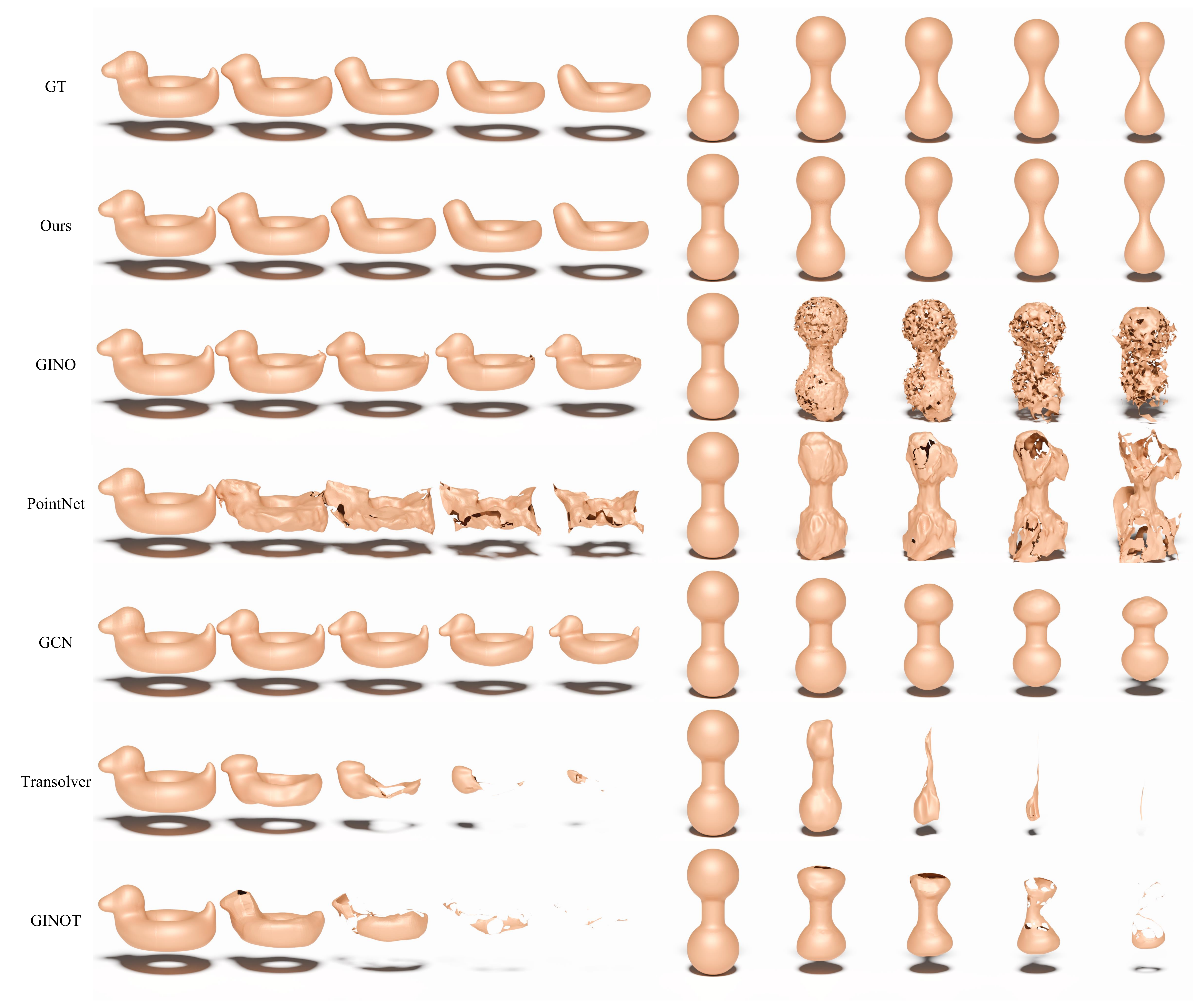}
    \caption{MCF rollout on Bob (left) and Dumbbell (right). Within each
    group, time advances from left to right. The top row shows the
    numerical reference.}
    \label{fig:mcf_evolution_complex}
\end{figure*}

\paragraph{Surface evolution.}
In Fig.~\ref{fig:mcf_evolution_complex}, MS-RPA-LNO reproduces the
gradual smoothing of Bob's head and tail and the symmetric narrowing
of the Dumbbell neck seen in the reference trajectories. GCN retains a pronounced head and tail on Bob and a
thicker neck on Dumbbell. GINO follows Bob's overall contraction, but
holes appear in both Dumbbell lobes and enlarge during rollout.
PointNet severely distorts both surfaces, whereas Transolver leaves
only small remnants by the final frame. With GINOT, Bob fragments and
the Dumbbell develops large openings before it collapses.

\begin{figure*}
    \centering
    \includegraphics[width=\textwidth]{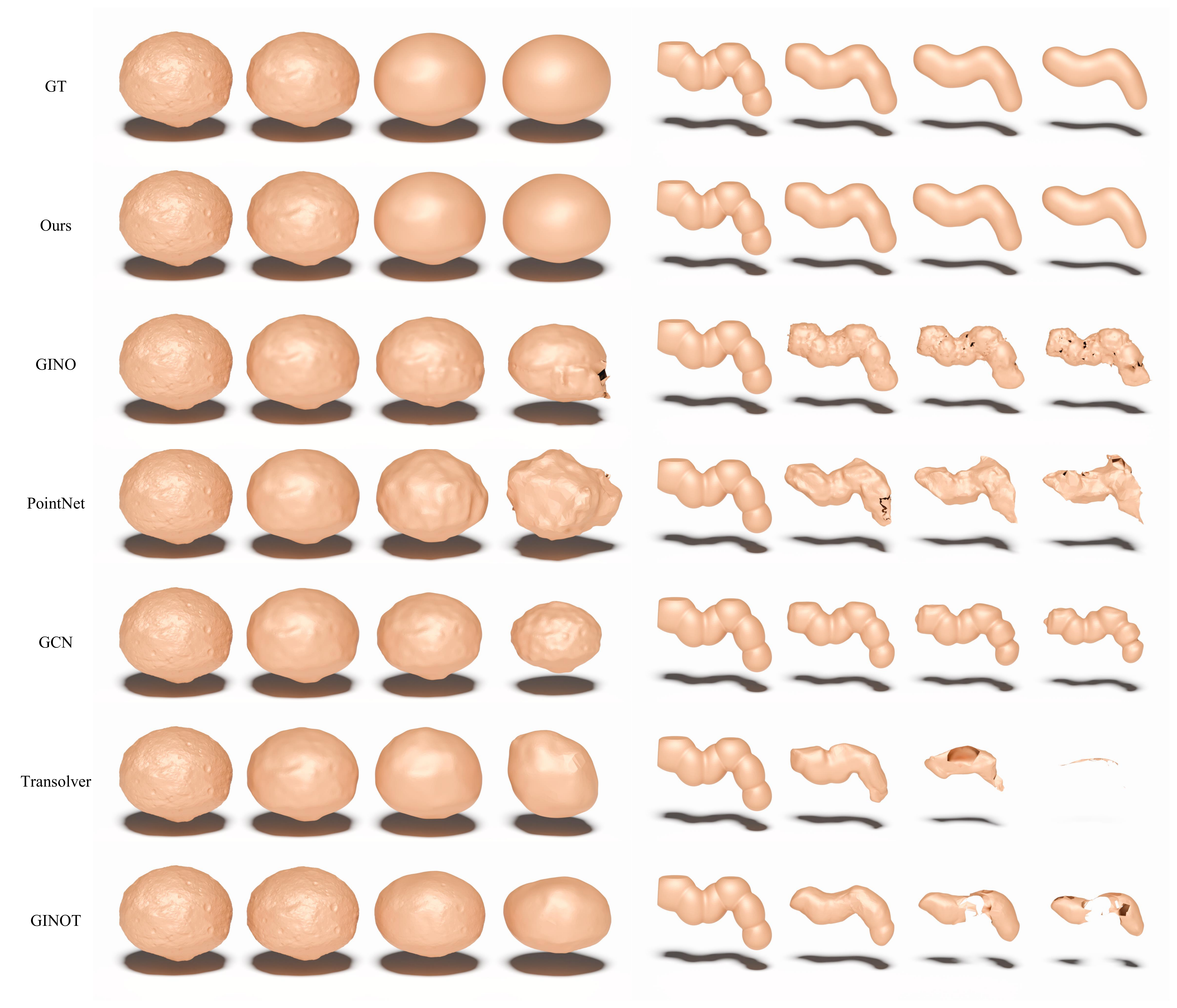}
    \caption{MCF rollout on a rough near-spherical surface (left) and a
    curved tube (right) from the Thingi10K25 test set. Within each group,
    time advances from left to right. The top row shows the numerical
    reference.}
    \label{fig:mcf_evolution_regular}
\end{figure*}

Figure~\ref{fig:mcf_evolution_regular} illustrates local smoothing on
two Thingi10K25 surfaces. MS-RPA-LNO smooths the rough near-spherical
surface and removes the bead-like variations along the tube while
preserving its bend and continuity. GCN retains the
bead-like profile, PointNet introduces irregular deformations, and the
Transolver tube nearly disappears. GINOT smooths the near-spherical
surface but develops a large opening at the bend of the tube, illustrating
how its accuracy varies even within one test set. In the GINO predictions,
small holes appear along the tube and an opening forms at the edge of
the near-spherical surface. Across the four examples, MS-RPA-LNO's lower
vertex errors are accompanied by close agreement with the reference in
both local smoothing and overall shape.

\subsection{Willmore flow}
\label{subsec:willmore}

We next evaluate MS-RPA-LNO on Willmore flow.
The fourth-order curvature terms and stronger numerical stiffness make this
problem more sensitive to local geometric errors and accumulated rollout
perturbations, providing a complementary test beyond the smoother MCF
dynamics.
Reference trajectories are computed using the open-source FEMuS
finite-element library~\cite{femus} with $n_t=40$ steps of size
$\Delta t_{\mathrm{sol}}=10^{-7}$. Every numerical state is retained, so
each frame interval is $\Delta t_n=\Delta t_{\mathrm{sol}}$. The training horizon
$T=40\Delta t_{\mathrm{sol}}=4\times10^{-6}$ contains $n_w=41$ snapshots
including the initial surface.
The trajectories are processed using the same reduced-state and supervision
construction described in Section~\ref{subsec:dataset_generation}.

\begin{figure}
  \centering
  \includegraphics[width=0.8\linewidth, height=0.4\textheight, keepaspectratio]
  {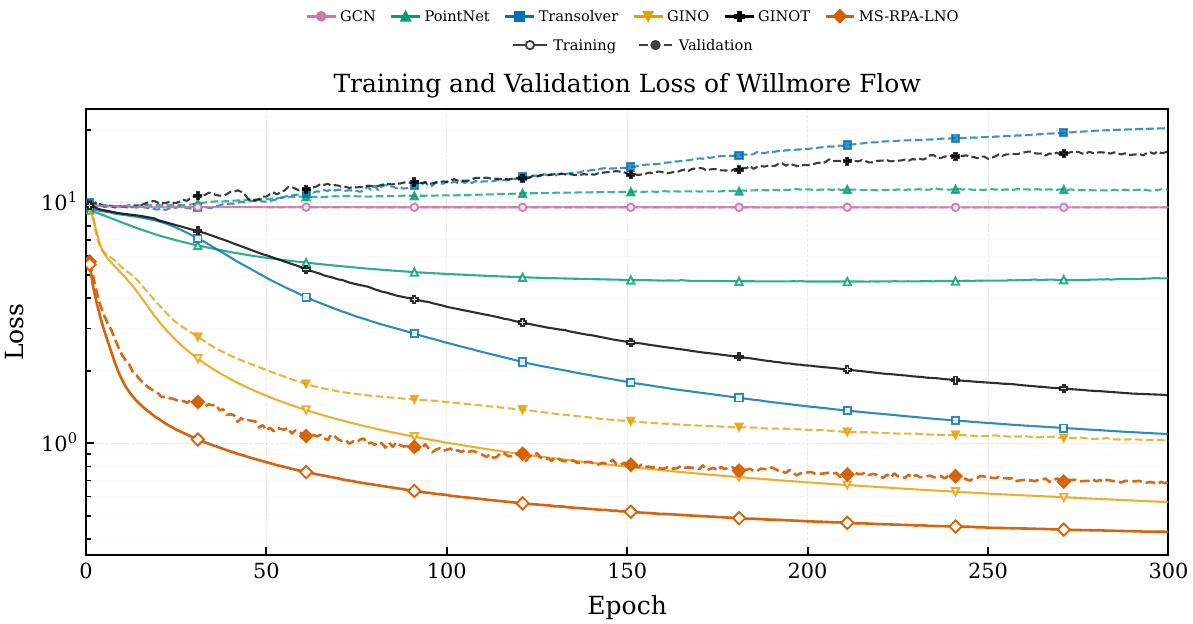}
  \caption{Time-stepper convergence for Willmore flow.
Solid and dashed curves show the training and validation values of
$\mathcal{L}_{\mathrm{ts}}$ in Eq.~\eqref{eq:ts_loss_seq}, respectively.
The vertical axis is logarithmic. For MS-RPA-LNO, the loss is evaluated
on the sampled Lagrangian points.}
  \label{fig:convergence_WF}
\end{figure}

\paragraph{Convergence behavior.}
The rise in validation loss is more pronounced for Transolver and
GINOT under Willmore flow than under MCF, as seen
in Figs.~\ref{fig:convergence_WF} and~\ref{fig:convergence_MCF}. For both models, training loss
continues to fall while validation loss rises through most of training,
with larger fluctuations for GINOT. PointNet's training loss levels off
after an initial decrease, while its validation loss rises to a high
plateau. Both GCN losses remain high and nearly constant, indicating
underfitting.

GINO achieves the lowest validation loss among the baselines.
MS-RPA-LNO attains the lowest training and validation losses overall.
Both fall sharply in the early epochs, and the validation loss continues
to decline with minor fluctuations. By epoch~300, its validation loss
is approximately \(0.68\), compared with \(1.0\) for GINO, and its
absolute training--validation gap is smaller.

\begin{figure*}
    \centering
    \includegraphics[width=\textwidth]
    {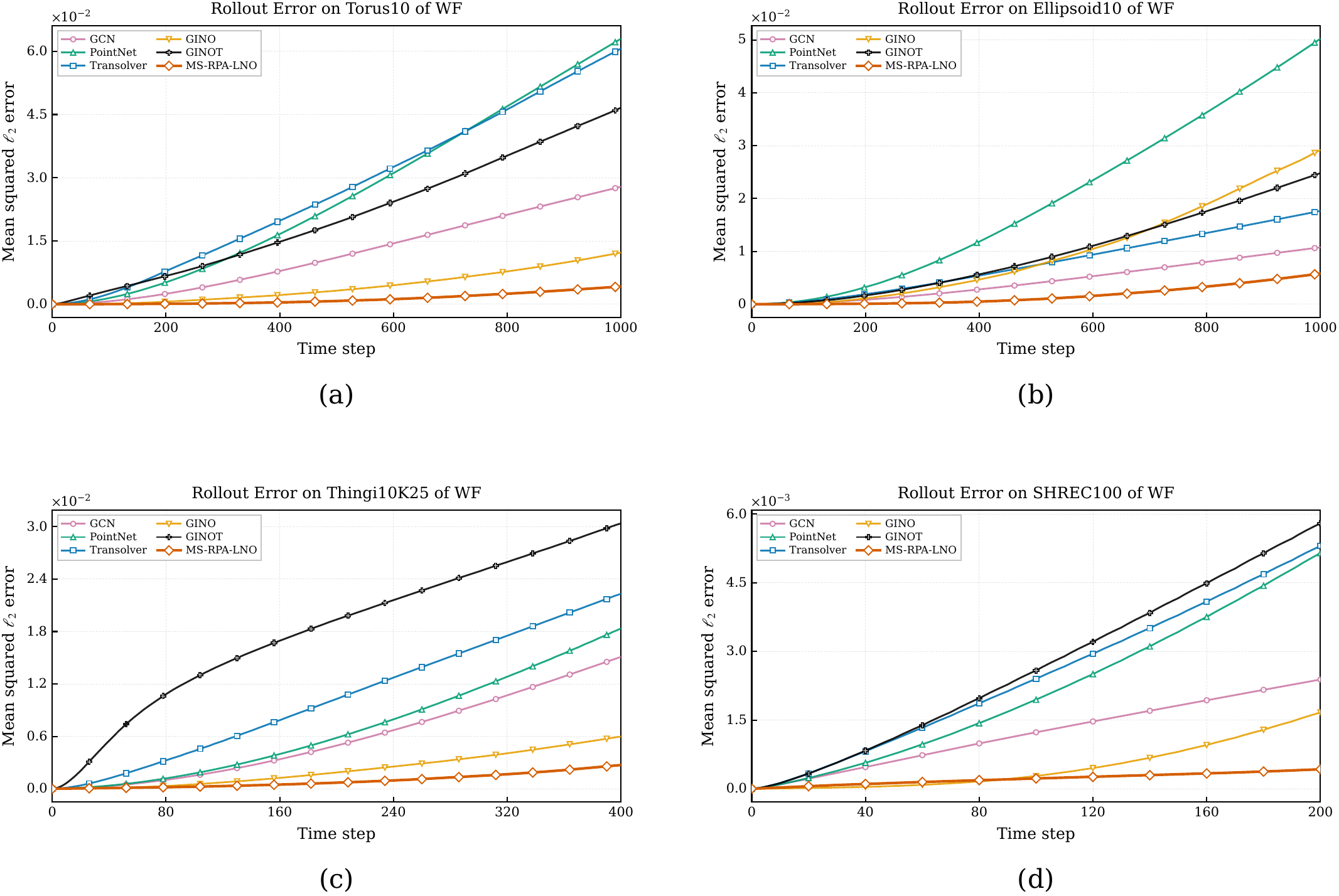}
    \caption{
    Accumulation of full-order mean-squared error during Willmore-flow rollout
    on (a) Torus10, (b) Ellipsoid10, (c) Thingi10K25, and
    (d) SHREC100.
    }
    \label{fig:willmore_error_accumulation}
\end{figure*}

\paragraph{Prediction accuracy, rollout stability, and computational efficiency.}
Table~\ref{tab:willmore_results} shows that MS-RPA-LNO achieves the
lowest full-order MSE in 10 of the 11 reported settings, including the
final horizon on every dataset. Relative to the best baseline on
each parametric test set, its $25T$ MSE is $65.6\%$ lower on Torus10
(GINO) and $46.3\%$ lower on Ellipsoid10 (GCN).
Figure~\ref{fig:willmore_error_accumulation} shows how the errors of
MS-RPA-LNO and GINO diverge beyond the training horizon on Thingi10K25
and SHREC100. On Thingi10K25, the two
methods have similar errors at $T$, but MS-RPA-LNO's MSE is $63.0\%$
lower at $5T$ and $53.7\%$ lower at $10T$. On SHREC100, GINO initially
leads at $T$ ($4.06\times10^{-5}$ versus $1.05\times10^{-4}$ for
MS-RPA-LNO). By $5T$, MS-RPA-LNO has the lower MSE
($4.25\times10^{-4}$ versus $1.67\times10^{-3}$), a $74.6\%$ reduction.

\begin{table*}
\centering
\caption{
Full-order mean-squared errors for Willmore-flow prediction on three
held-out test sets and the SHREC100 validation set. Red and blue denote
the lowest and second-lowest errors at each horizon, respectively.
}
\label{tab:willmore_results}
\scriptsize
\renewcommand{\arraystretch}{1.05}

{%
\setlength{\tabcolsep}{1.0pt}

\begin{tabular*}{\tblwidth}
{@{\extracolsep{\fill}}l*{11}{c}@{}}
\toprule
 & \multicolumn{3}{c}{Torus10}
 & \multicolumn{3}{c}{Ellipsoid10}
 & \multicolumn{3}{c}{Thingi10K25}
 & \multicolumn{2}{c}{SHREC100} \\
\cmidrule(lr){2-4}
\cmidrule(lr){5-7}
\cmidrule(lr){8-10}
\cmidrule(lr){11-12}
Model
& $T$ & $10T$ & $25T$
& $T$ & $10T$ & $25T$
& $T$ & $5T$ & $10T$
& $T$ & $5T$ \\
\midrule

PointNet
& 2.41e-04 & 1.66e-02 & 6.30e-02
& 1.30e-04 & 1.18e-02 & 5.02e-02
& 3.59e-04 & 5.82e-03 & 1.83e-02
& 5.66e-04 & 5.15e-03 \\

GCN
& 1.20e-04 & 7.87e-03 & 2.79e-02
& 3.99e-05 & \textcolor{blue}{2.80e-03}
& \textcolor{blue}{1.08e-02}
& 3.11e-04 & 4.94e-03 & 1.51e-02
& 4.74e-04 & 2.39e-03 \\

Transolver
& 4.62e-04 & 1.98e-02 & 6.06e-02
& 1.05e-04 & 5.41e-03 & 1.76e-02
& 1.18e-03 & 1.03e-02 & 2.23e-02
& 8.17e-04 & 5.30e-03 \\

GINO
& \textcolor{blue}{9.38e-06}
& \textcolor{blue}{2.16e-03}
& \textcolor{blue}{1.22e-02}
& \textcolor{blue}{1.80e-05}
& 4.52e-03
& 2.91e-02
& \textcolor{blue}{8.66e-05}
& \textcolor{blue}{1.87e-03}
& \textcolor{blue}{5.88e-03}
& \textcolor{red}{4.06e-05}
& \textcolor{blue}{1.67e-03} \\

GINOT
& 1.12e-03 & 1.47e-02 & 4.69e-02
& 8.16e-05 & 5.65e-03 & 2.47e-02
& 5.52e-03 & 1.94e-02 & 3.04e-02
& 8.29e-04 & 5.82e-03 \\

MS-RPA-LNO
& \textcolor{red}{5.97e-06}
& \textcolor{red}{4.31e-04}
& \textcolor{red}{4.20e-03}
& \textcolor{red}{4.77e-06}
& \textcolor{red}{4.96e-04}
& \textcolor{red}{5.80e-03}
& \textcolor{red}{8.31e-05}
& \textcolor{red}{6.92e-04}
& \textcolor{red}{2.72e-03}
& \textcolor{blue}{1.05e-04}
& \textcolor{red}{4.25e-04} \\

\bottomrule
\end{tabular*}
}
\end{table*}

For the complete Willmore trajectory on Bob, MS-RPA-LNO takes $3.33$~s
compared with $1255.80$~s for the FEMuS finite-element solver, a
$377.1\times$ speedup (Table~\ref{tab:willmore_runtime}). It also runs
faster than GINO ($3.76$~s), the most accurate baseline in nine of the
11 settings.

\begin{table*}
\centering
\caption{Wall-clock time for Willmore flow on the Bob mesh
(5,850 vertices) over a horizon of $25T$.
Speedup is measured relative to the FEMuS finite-element solver.}
\label{tab:willmore_runtime}
\scriptsize
\renewcommand{\arraystretch}{1.05}

{%
\setlength{\tabcolsep}{1.0pt}

\begin{tabular*}{\tblwidth}
{@{\extracolsep{\fill}}*{3}{c}@{}}
\toprule
Method & Runtime (s) & Speedup \\
\midrule
FEMuS
& 1255.80 & $1.0\times$ \\

PointNet
& 1.48 & $848.5\times$ \\

GCN
& 3.10 & $405.1\times$ \\

Transolver
& 6.94 & $181.0\times$ \\

GINO
& 3.76 & $334.0\times$ \\

GINOT
& 15.11 & $83.1\times$ \\

MS-RPA-LNO
& 3.33 & $377.1\times$ \\
\bottomrule
\end{tabular*}
}
\end{table*}

\begin{figure*}
    \centering
    \includegraphics[width=\textwidth]{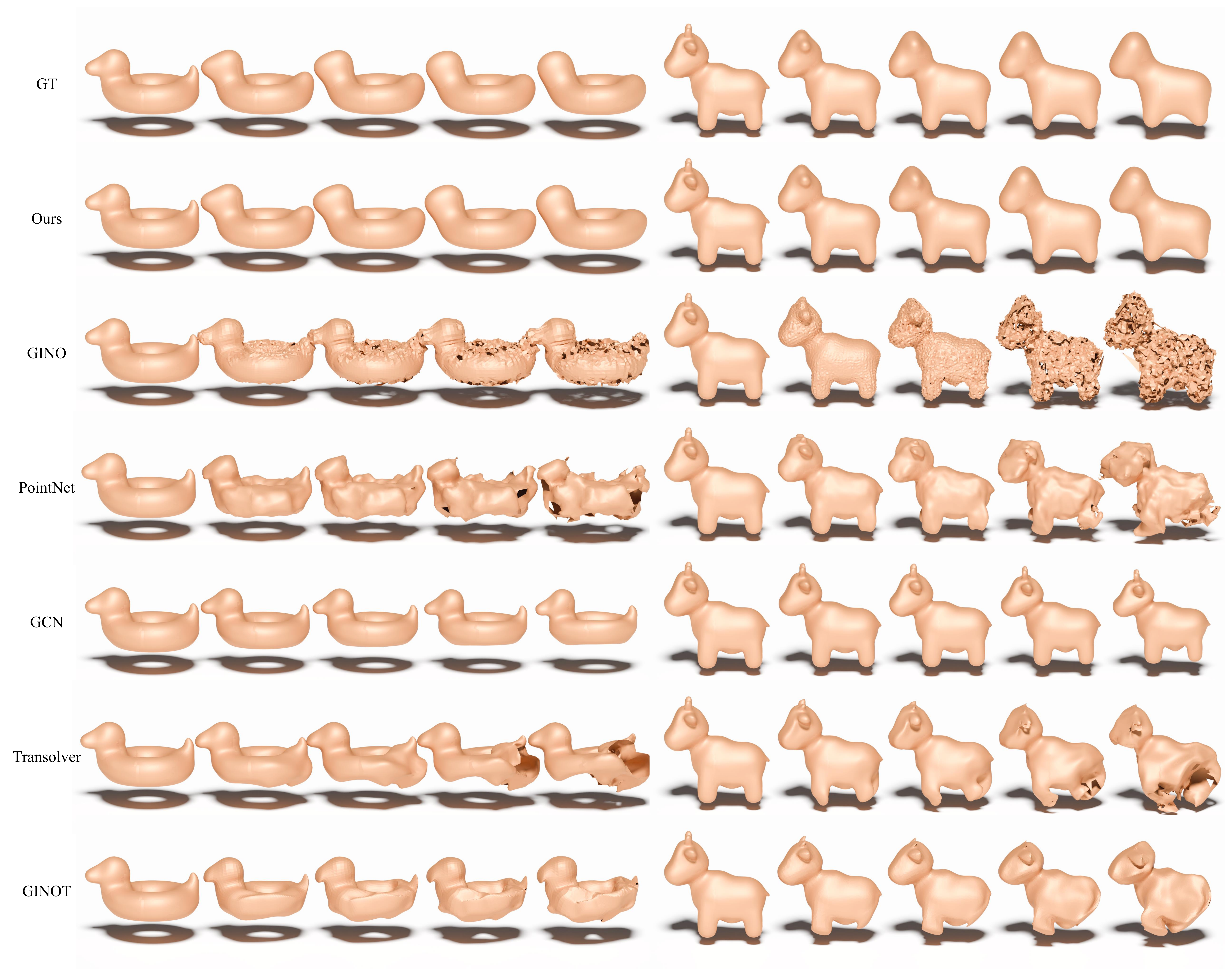}
    \caption{Willmore-flow rollout on Bob (left) and Spot (right).
    Time advances from left to right within each group. The top row
    shows the numerical reference.}
    \label{fig:willmore_evolution_set1}
\end{figure*}

\paragraph{Surface evolution.}
As shown in Fig.~\ref{fig:willmore_evolution_set1}, MS-RPA-LNO follows
the reference as Bob's head and tail round off and Spot's ears become
less distinct. GCN retains these features even in the final frame,
underestimating the extent of smoothing. PointNet produces increasingly
wrinkled surfaces, while Transolver develops pronounced folds near Bob's
tail and Spot's hindquarters. GINOT progressively distorts Spot's body
proportions, most visibly in the shortening of the hind legs.

\begin{figure*}
    \centering
    \includegraphics[width=\textwidth]{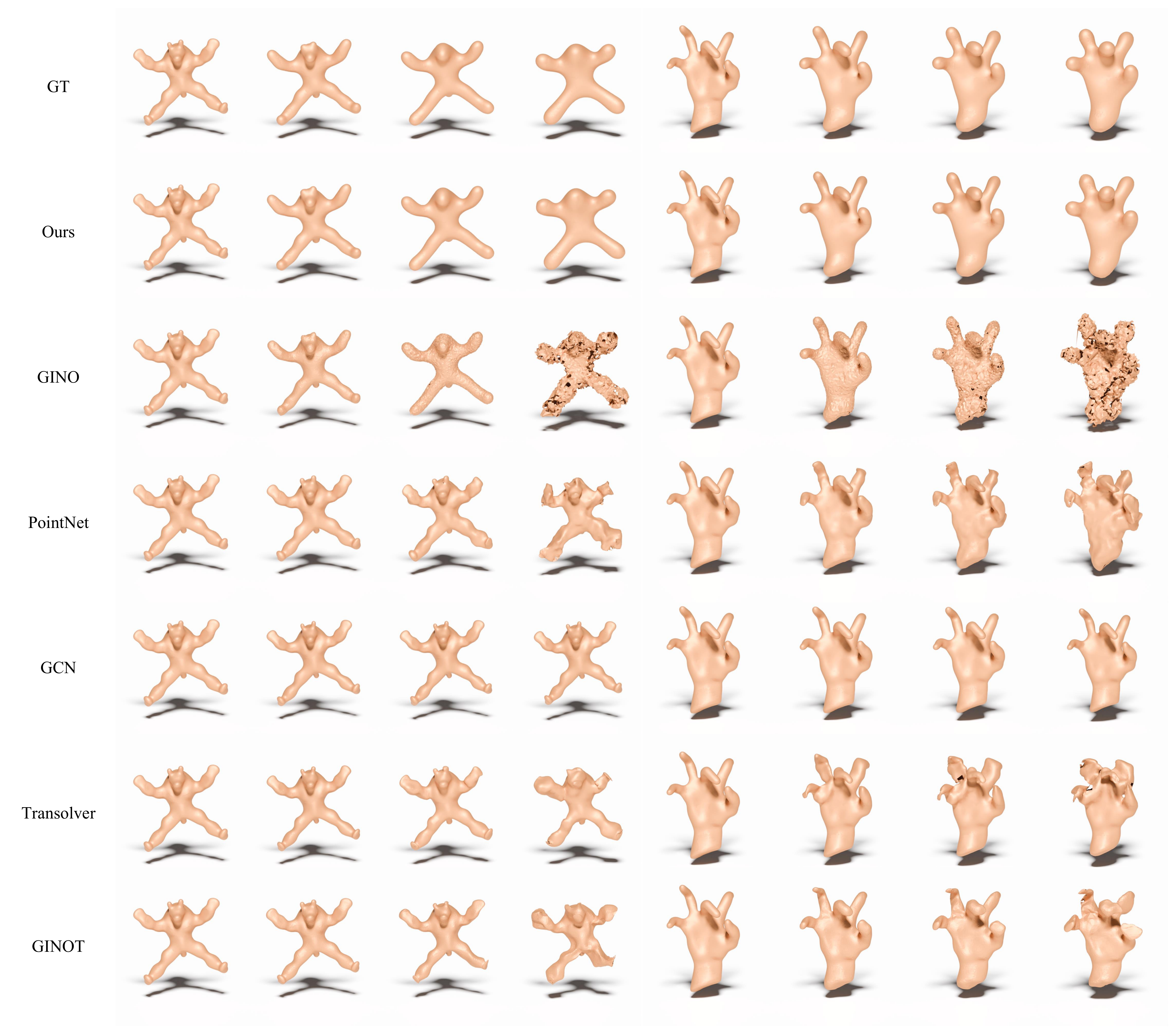}
    \caption{Willmore-flow rollout on Armadillo (left) and Hand (right)
    from the SHREC100 validation set. Time advances from left to right
    within each group. The top row shows the numerical reference.}
    \label{fig:willmore_evolution_set2}
\end{figure*}

The Armadillo and Hand trajectories in Fig.~\ref{fig:willmore_evolution_set2}
show the smoothing of limb junctions and the rounding of fingertips and
palm. MS-RPA-LNO reproduces these changes while preserving the arrangement
of the limbs and fingers. GCN again retains much of the initial detail.
PointNet, Transolver, and GINOT progressively distort the appendages,
with bending and folding most evident near the tips.

Tables~\ref{tab:mcf_error} and~\ref{tab:willmore_results} show a change
in baseline ranking with the governing flow. GINOT outperforms GINO on
three of the four MCF datasets, whereas GINO is the strongest baseline
overall for Willmore flow.
GINO preserves the overall contours, but its surfaces become rough and
develop holes during extended rollout. MS-RPA-LNO combines low prediction
errors with smooth, coherent surface evolution across all four examples.
Its consistently strong performance on both second-order MCF and
fourth-order Willmore flow demonstrates the effectiveness of the proposed
framework across diverse geometries and different orders of geometric PDEs.

\subsection{Ablation study}
\label{subsec:ablation}

For MCF, we examine the surface points used for time stepping, the
prediction target, the latent processor, and the geometric encoding.
We then vary the number of time steps predicted per evaluation.
All variants share the same
training and evaluation settings unless otherwise specified.

\paragraph{Prediction target and model architecture.}
Table~\ref{tab:ablation_progressive} traces the progression from full-order
GINO to MS-RPA-LNO for MCF. In this ablation, GINO predicts future
coordinates directly at every mesh vertex. R-GINO retains the Fourier
neural operator (FNO) processor and predicts coordinates directly on the
sampled surface points. R-LGINO uses the same reduced representation and
FNO processor to predict frame-averaged Lagrangian velocities, which are
integrated to obtain point trajectories. RPA-LNO retains the velocity
target and replaces the FNO processor with a Physics-Attention-based latent processor. MS-RPA-LNO retains this processor
and augments the point features with the scaled and harmonic components
in Eq.~\eqref{eq:mscale_hybrid} before neighborhood aggregation.

\begin{table*}[pos=!htbp]
\centering
\caption{MCF rollout MSE on the Ellipsoid10 test set and the SHREC100
validation set. MSE is averaged over all mesh vertices for GINO and over
the sampled Lagrangian points for the four reduced-order models.
Red and blue denote the lowest and second-lowest MSE in each column,
respectively.}
\label{tab:ablation_progressive}
\small
\renewcommand{\arraystretch}{1.05}
\begin{tabular*}{\tblwidth}{@{\extracolsep{\fill}}l*{5}{c}@{}}
\toprule
 & \multicolumn{3}{c}{Ellipsoid10} & \multicolumn{2}{c}{SHREC100} \\
\cmidrule(lr){2-4} \cmidrule(lr){5-6}
Model & $T$ & $5T$ & $10T$ & $T$ & $2T$ \\
\midrule
GINO
& 1.42e-02 & 1.74e-01 & 7.13e-02
& 1.01e-02 & 3.91e-02 \\
R-GINO
& 8.78e-04 & 1.16e-02 & 3.76e-02
& 5.44e-04 & 2.81e-03 \\
R-LGINO
& 2.47e-06 & 5.56e-05 & 2.28e-04
& 7.93e-05 & 2.95e-04 \\
RPA-LNO
& \textcolor{blue}{2.38e-06} & \textcolor{blue}{5.33e-05} & \textcolor{blue}{2.08e-04}
& \textcolor{blue}{5.82e-05} & \textcolor{blue}{2.19e-04} \\
MS-RPA-LNO
& \textcolor{red}{7.67e-07} & \textcolor{red}{1.25e-05} & \textcolor{red}{4.98e-05}
& \textcolor{red}{4.97e-05} & \textcolor{red}{1.62e-04} \\
\bottomrule
\end{tabular*}
\end{table*}

For direct position prediction, R-GINO gives a lower MSE on the sampled
points than GINO does on the full mesh at every reported horizon.
Among the four reduced-order models, rollout MSE decreases at each stage
in all five comparisons. Switching from direct position prediction
(R-GINO) to velocity prediction (R-LGINO) reduces MSE by $99.4\%$ on
Ellipsoid10 at $10T$ and by $89.5\%$ on SHREC100 at $2T$. Replacing the
FNO with Physics-Attention further reduces MSE at these horizons by
$8.8\%$ and $25.8\%$, respectively.

With the velocity target and Physics-Attention processor fixed,
multi-scale encoding reduces MSE relative to RPA-LNO by $76.1\%$ on
Ellipsoid10 at $10T$ and by $26.0\%$ on SHREC100 at $2T$.
MS-RPA-LNO achieves the lowest rollout MSE at every reported horizon
on both datasets.

\paragraph{Time-decoupled multi-step prediction.}
We vary the number of successive velocity fields predicted per model
evaluation, $w\in\{1,5,10,20\}$, with all other model and training settings
fixed. Increasing $w$ reduces the number of recursive evaluations needed
to reach a given physical time.

\begin{table*}
\centering
\caption{
Ablation study of the time-decoupled multi-step prediction strategy for mean
curvature flow. Lower values indicate better accuracy. The best and second-best
results are highlighted in red and blue, respectively.
}
\label{tab:ablation_timestep}

\scriptsize
\renewcommand{\arraystretch}{1.05}

{%
\setlength{\tabcolsep}{1.0pt}

\begin{tabular*}{\tblwidth}
{@{\extracolsep{\fill}}l*{11}{c}@{}}
\toprule
 & \multicolumn{3}{c}{Torus10} 
 & \multicolumn{3}{c}{Ellipsoid10} 
 & \multicolumn{3}{c}{Thingi10K25} 
 & \multicolumn{2}{c}{SHREC100} \\
\cmidrule(lr){2-4} \cmidrule(lr){5-7}
\cmidrule(lr){8-10} \cmidrule(lr){11-12}
Model 
& $T$ & $5T$ & $10T$ 
& $T$ & $5T$ & $10T$ 
& $T$ & $5T$ & $7T$
& $T$ & $2T$ \\
\midrule

Pred 1
& 1.16e-06 & \textcolor{blue}{1.93e-05} & \textcolor{blue}{8.22e-05} 
& 1.60e-06 & 3.04e-05 & 1.09e-04 
& 3.87e-04 & 4.00e-03 & 6.67e-03
& 8.02e-05 & 3.52e-04 \\

Pred 5 
& \textcolor{blue}{1.11e-06}
& 2.39e-05
& 9.25e-05
& \textcolor{blue}{1.30e-06}
& \textcolor{blue}{2.75e-05}
& \textcolor{blue}{1.02e-04}
& \textcolor{blue}{2.07e-04}
& \textcolor{blue}{3.12e-03}
& \textcolor{blue}{5.11e-03} 
& 6.80e-05 & 2.61e-04 \\

Pred 10
& \textcolor{red}{3.93e-07}
& \textcolor{red}{5.99e-06}
& \textcolor{red}{1.83e-05} 
& \textcolor{red}{7.67e-07}
& \textcolor{red}{1.25e-05}
& \textcolor{red}{4.98e-05}
& \textcolor{red}{1.50e-04}
& \textcolor{red}{2.01e-03}
& \textcolor{red}{3.86e-03}
& \textcolor{blue}{4.97e-05}
& \textcolor{red}{1.62e-04} \\

Pred 20
& 2.10e-06 & 4.94e-05 & 2.23e-04 
& 3.67e-06 & 8.47e-05 & 6.67e-04 
& 2.34e-04 & 3.77e-03 & 6.78e-03
& \textcolor{red}{4.71e-05}
& \textcolor{blue}{1.68e-04} \\

\bottomrule
\end{tabular*}
}
\end{table*}

Increasing the prediction window from $w=1$ to $w=10$ reduces the $10T$
rollout MSE by $77.7\%$ on Torus10 and $54.3\%$ on Ellipsoid10
(Table~\ref{tab:ablation_timestep}). Doubling the window from 10 to 20 steps
halves the number of model evaluations over the same rollout horizon, but
increases the final-horizon MSE on all four datasets. The 20-step window
improves on $w=10$ only on SHREC100 at $T$, where the MSE decreases from
$4.97\times10^{-5}$ to $4.71\times10^{-5}$. These results favor a moderate
prediction window for long-horizon extrapolation. We therefore use $w=10$
in the main experiments.

\subsection{Sensitivity to reduced-graph construction}
\label{subsec:sampling_radius_sensitivity}

The sampling ratio $\rho$ determines how densely the Lagrangian points
sample the surface, while the graph radius $r$ sets the spatial extent of
each point's neighborhood. To examine how these choices affect prediction
accuracy and inference cost, we evaluate five configurations for mean
curvature flow on the SHREC100 validation set
(Table~\ref{tab:sampling_radius_sensitivity}). We pair lower sampling
ratios with larger radii and keep the remaining settings fixed.

\begin{table*}
\centering
\caption{
Sensitivity of MS-RPA-LNO to the sampling ratio $\rho$ and graph radius $r$
for mean curvature flow on SHREC100. The table reports the mean node count
$\bar{M}$ (rounded to the nearest integer, with ties rounded up), rollout MSE
at $2T$, inference time, and peak GPU memory. The best and second-best
rollout MSE results are highlighted in red and blue, respectively.
}
\label{tab:sampling_radius_sensitivity}
\scriptsize
\renewcommand{\arraystretch}{1.05}

{%
\setlength{\tabcolsep}{1.0pt}

\begin{tabular*}{\tblwidth}
{@{\extracolsep{\fill}}*{6}{c}@{}}
\toprule
\multicolumn{3}{c}{Reduced graph}
& \multicolumn{1}{c}{Accuracy}
& \multicolumn{2}{c}{Inference cost} \\
\cmidrule(lr){1-3}
\cmidrule(lr){4-4}
\cmidrule(lr){5-6}
Sampling ratio $\rho$
& Radius $r$
& Mean nodes $\bar{M}$
& MSE at $2T$
& Time (s)
& Peak memory (GB) \\
\midrule

0.05 & 0.15 & 464
& \textcolor{blue}{2.34e-04}
& 11.69
& 0.55 \\

0.15 & 0.10 & 1384
& \textcolor{red}{1.62e-04}
& 24.92
& 3.25 \\

0.25 & 0.05 & 2304
& 3.60e-04
& 29.12
& 4.78 \\

0.50 & 0.02 & 4604
& 1.01e-03
& 49.70
& 9.93 \\

1.00 & 0.01 & 9202
& 8.82e-04
& 135.10
& 15.62 \\

\bottomrule
\end{tabular*}
}
\end{table*}

\begin{figure*}
\centering
\includegraphics[width=0.98\textwidth]
{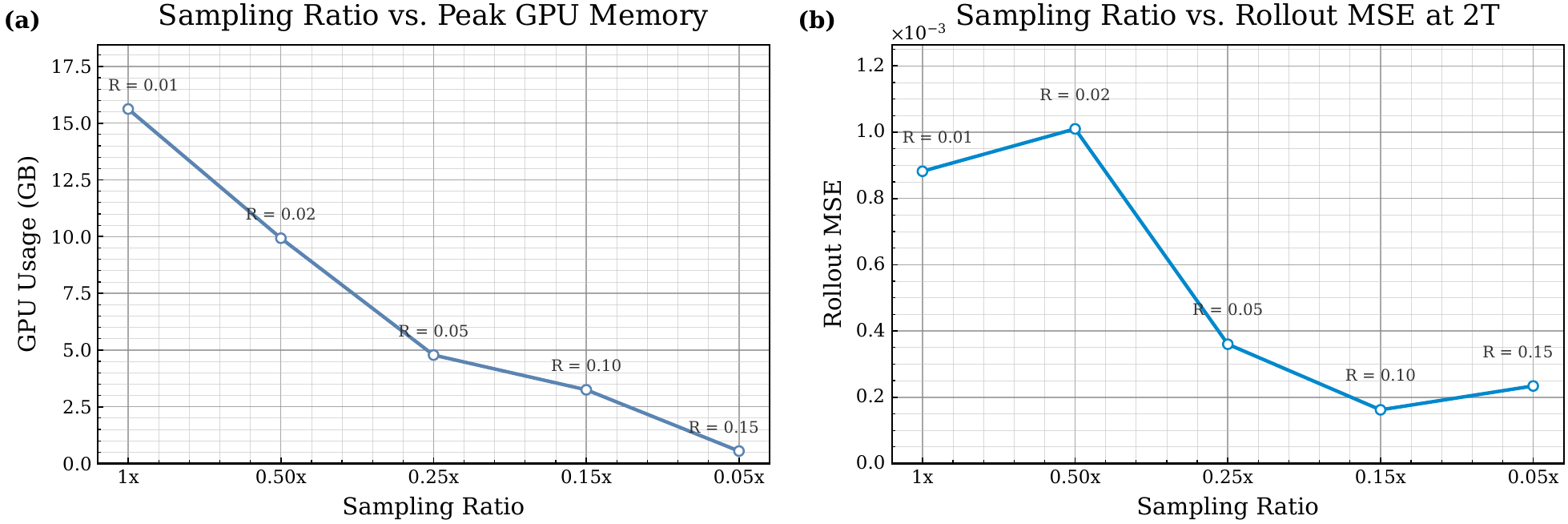}
\caption{
Peak GPU memory (a) and rollout MSE at $2T$ (b) for mean curvature flow on
SHREC100. Sampling ratios decrease from left to right. Each point is labeled
with its graph radius.
}
\label{fig:sampling_radius_sensitivity}
\end{figure*}

Figure~\ref{fig:sampling_radius_sensitivity} shows that peak GPU memory
decreases steadily as the graph becomes sparser, whereas the rollout error
reaches a minimum at an intermediate sampling ratio.
The configuration $(\rho,r)=(0.15,0.10)$ retains 1,384 points on average
and yields the lowest MSE at $2T$, $1.62\times10^{-4}$.
All three denser configurations have higher errors and require more time
and memory. Relative to $(1.00,0.01)$, the selected configuration reduces
the MSE by $81.6\%$, inference time from 135.10 to 24.92~s, and peak
GPU memory from 15.62 to 3.25~GB.

At $(0.05,0.15)$, inference takes only 11.69~s and uses 0.55~GB, but the
MSE rises to $2.34\times10^{-4}$. This sparsest configuration is therefore
attractive when memory is limited. When constructing the graph at evaluation time,
the neighborhood radius can be chosen according to the spacing of the
sampled surface points. We select $(\rho,r)=(0.15,0.10)$ for MCF based on
the $2T$ rollout error on SHREC100.

\subsection{Discretization robustness and resolution-adaptive reconstruction}
\label{subsec:resolution_generalization}

\begin{figure*}
    \centering
    \includegraphics[width=\textwidth]
    {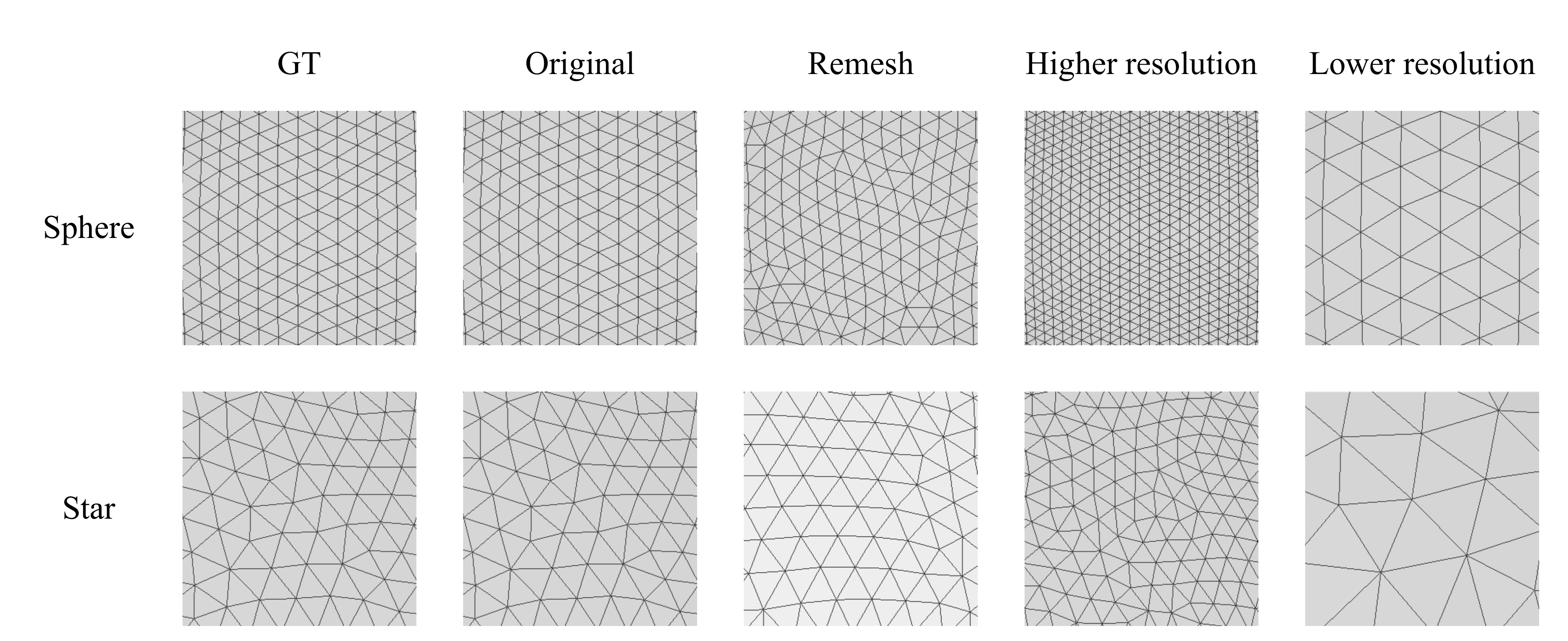}
    \caption{Local triangulations of the Sphere and Star reference surfaces and the four query meshes.}
    \label{fig:resolution_meshes}
\end{figure*}

For each of the Sphere and Star geometries, we compute a single reduced
MCF rollout from points sampled on the Original mesh. At each saved time,
we fix the initial and predicted reduced states and evaluate the trained
lifting operator in Eq.~\eqref{eq:rom_operator} on four query meshes:
Original, Remeshed, Higher-resolution, and Lower-resolution.
Figure~\ref{fig:resolution_meshes} illustrates the differences in vertex
placement, density, and connectivity across the four query meshes.

\begin{figure*}
    \centering
    \includegraphics[width=\textwidth]
    {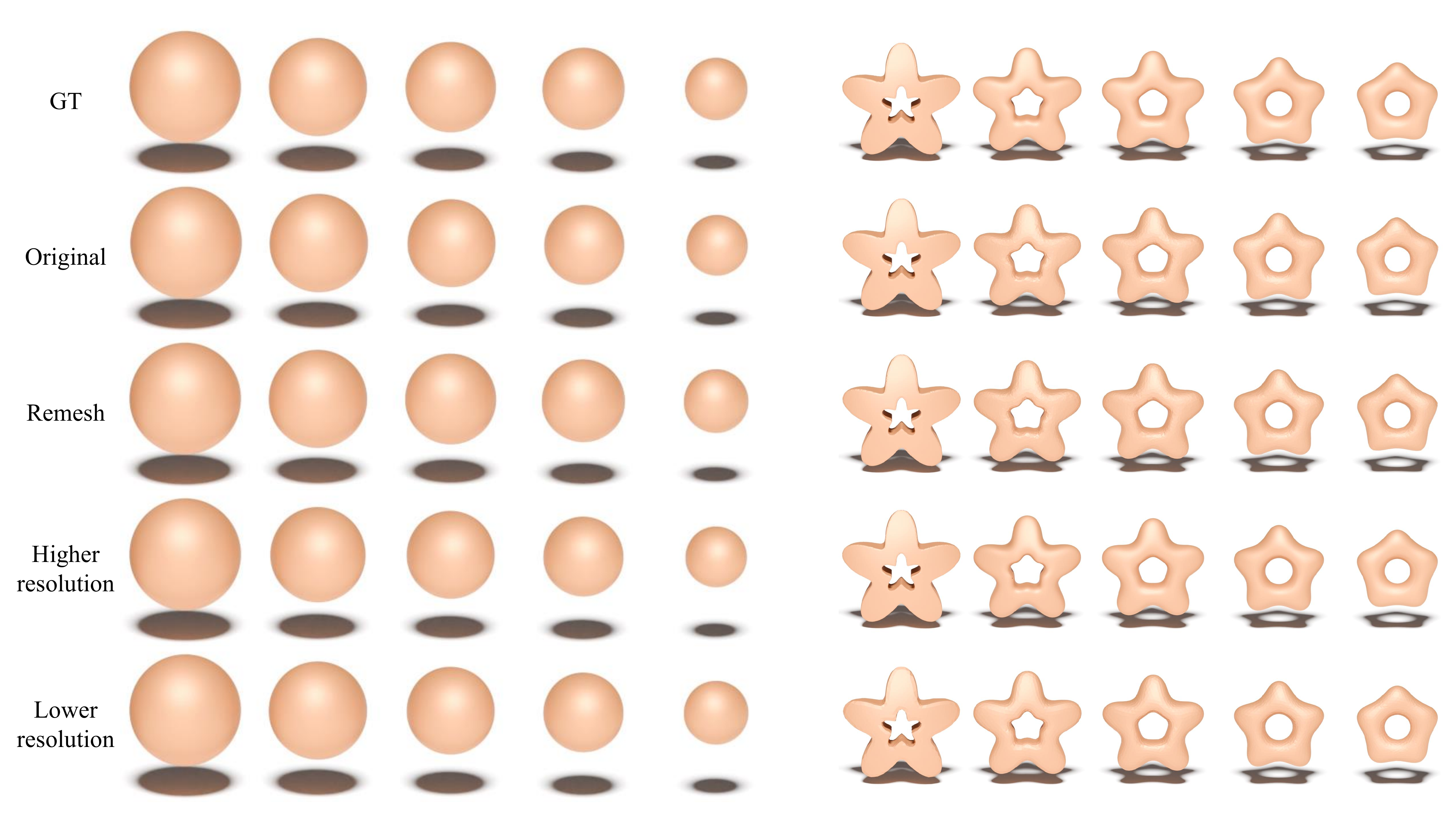}
    \caption{MCF evolution of Sphere (left) and Star (right). The top row shows
    the numerical reference and the remaining rows show reconstructions
    on the four query meshes at the same rollout times.}
    \label{fig:resolution_visualization}
\end{figure*}

\begin{table*}
\centering
\caption{Full-order rollout MSE on the four query meshes for Sphere and Star.}
\label{tab:resolution_robustness}
\scriptsize
\renewcommand{\arraystretch}{1.05}

{%
\setlength{\tabcolsep}{1.0pt}

\begin{tabular*}{\tblwidth}
{@{\extracolsep{\fill}}*{6}{c}@{}}
\toprule
& \multicolumn{2}{c}{Sphere}
& \multicolumn{3}{c}{Star} \\
\cmidrule(lr){2-3}
\cmidrule(lr){4-6}
Discretization
& $T$ & $6T$
& $T$ & $5T$ & $10T$ \\
\midrule
Original
& $1.76\times10^{-6}$
& $3.20\times10^{-5}$
& $3.93\times10^{-5}$
& $1.02\times10^{-4}$
& $2.71\times10^{-4}$ \\

Remeshed
& $1.76\times10^{-6}$
& $3.23\times10^{-5}$
& $3.97\times10^{-5}$
& $1.04\times10^{-4}$
& $2.77\times10^{-4}$ \\

Higher-resolution
& $1.77\times10^{-6}$
& $3.21\times10^{-5}$
& $4.18\times10^{-5}$
& $1.07\times10^{-4}$
& $2.75\times10^{-4}$ \\

Lower-resolution
& $1.75\times10^{-6}$
& $3.20\times10^{-5}$
& $2.90\times10^{-5}$
& $9.03\times10^{-5}$
& $2.49\times10^{-4}$ \\
\bottomrule
\end{tabular*}
}
\end{table*}

In Fig.~\ref{fig:resolution_visualization}, all four reconstructions
follow the contraction of the Sphere and the progressive rounding of
the Star's tips and central opening observed in the numerical reference.
For the Sphere, the full-order MSE differs from that on the original
mesh by less than $1\%$ at both $T$ and $6T$. For the Star, the
full-order MSE stays below $2.8\times10^{-4}$ on all four query meshes
at the three reported horizons (Table~\ref{tab:resolution_robustness}).
These results show that MS-RPA-LNO maintains comparable reconstruction
accuracy across the tested discretizations. Each additional query mesh
reuses the same reduced trajectory and requires only the lifting step.

\section{Conclusion}
\label{sec:conclusion}

The experiments show that a sparse Lagrangian trajectory can support
accurate full-mesh prediction of both second-order mean curvature flow
and fourth-order Willmore flow. At each dataset's final reported horizon,
\methodname{} reduced the vertex-position MSE relative to the best
baseline for that dataset and flow by $70.1$--$99.7\%$ for MCF and
$46.3$--$74.6\%$ for Willmore flow
(Tables~\ref{tab:mcf_error} and~\ref{tab:willmore_results}).
On the Bob mesh, complete trajectories took $1.63$~s for MCF
and $3.33$~s for Willmore flow, giving approximately $274$- and $377$-fold
speedups over the respective numerical reference solvers
(Tables~\ref{tab:mcf_runtime} and~\ref{tab:willmore_runtime}).
The MCF reconstruction experiments on Sphere and Star also showed that
remeshing or changing the query resolution preserved comparable accuracy.
Each additional mesh reused the same trajectory and required only the
lifting step. The rollout experiments measure error accumulation over finite horizons
of up to $10T$ for MCF and $25T$ for Willmore flow, where $T$ is the duration
of a training trajectory for each flow. For MCF, \methodname{} had the
smallest absolute increase in MSE from $T$ to the final reported horizon
on all four datasets.
For Willmore flow on SHREC100, it overtook GINO between $T$ and $5T$ and
ended with $74.6\%$ lower MSE.

Training for each flow law requires numerical reference
trajectories, so applying the method to a new flow incurs an upfront
cost to generate training data. During inference, sampling density and
neighborhood radius affect both rollout accuracy and computational
cost. In the MCF sensitivity study
(Fig.~\ref{fig:sampling_radius_sensitivity}), the sparsest tested graph
used the least GPU memory and yielded a higher rollout error than the
selected configuration. This trade-off motivates
adaptive sampling that concentrates points in regions of rapid
curvature variation as the surface evolves. Extending the framework
to flows involving surface merging or splitting would require a
reconstruction procedure that can represent changes in surface topology.

\section*{Abbreviations}

\noindent\begin{tabular}{@{}ll@{}}
FPS & Farthest point sampling \\
GNO & Graph neural operator \\
GPDE & Geometric partial differential equation \\
MCF & Mean curvature flow \\
MSE & Mean squared error \\
\methodname{} & Multi-scale reduced-order Physics-Attention Lagrangian neural operator \\
PDE & Partial differential equation \\
ROM & Reduced-order modeling \\
WF & Willmore flow \\
\end{tabular}

\appendix

\section{Proof of the reduced-order error estimate}
\label{app:reduced_order_error_proof}

\subsection{Block stability and reference defects}

Fix a rollout at frame times $0=t_0<\cdots<t_{N_t}=t_{\max}$.
All block indices below satisfy
$k\ge0$, $0\le s\le w$, and $kw+s\le N_t$. This convention includes
every available prefix of the last block. The sampling indices, model
parameters, and preprocessing parameters are fixed. Each evaluation of
$B_s$ in Eq.~\eqref{eq:block_prefix_map} includes graph construction from
its own block-start coordinates.

\begin{assumption}[Stability and accuracy at each block offset]
\label{ass:app_block}
For each offset $s$, constants $K_s,\delta_s\ge0$ satisfy
\begin{align}
\|B_s(\widehat{\mathbf Y}^{kw})-B_s(\mathbf Y^{kw})\|_M
 &\le K_s\|\widehat{\mathbf Y}^{kw}-\mathbf Y^{kw}\|_M,
\label{eq:app_block_stability}\\
\|B_s(\mathbf Y^{kw})-\mathbf Y^{kw+s}\|_M &\le \delta_s
\label{eq:app_block_defect}
\end{align}
at every admissible block start. We take $K_0=1$ and $\delta_0=0$.
\end{assumption}

The two constants describe distinct effects along the given rollout.
For $K_s$, we evaluate the same map $B_s$ from the predicted and reference
starts of each block. The ratio of the output difference to the input
difference gives the sensitivity for that pair when the two starts differ.
If the $j$th position increment $\widehat{\mathbf D}_j$ is Lipschitz on
the compared pairs with
constant $\ell_j$, one may take $K_s=1+\sum_{j=1}^s\ell_j$ by
Eq.~\eqref{eq:block_prefix_map}. With fixed radius neighborhoods, this
condition can be studied through the Lipschitz constants of the
coordinate-dependent network operations. The model rebuilds the
neighborhoods at each block start, so a pair of points close to the
search-radius threshold can gain or lose an edge under a small coordinate
perturbation. A uniform sensitivity estimate across initial surfaces
therefore requires either a margin that keeps neighborhood memberships
fixed under the relevant perturbations or control of the resulting
changes in the network output.

For $\delta_s$, we start the block at the sampled numerical reference
and compare the predicted positions at offset $s$ with the positions of
the same points in the full-order trajectory. On one complete reference
block, the position loss is exactly
\begin{equation}
\mathcal L_{\mathrm{pos}}^{kw}
=\frac{1}{3w}\sum_{s=1}^{w}
  \|B_s(\mathbf Y^{kw})-\mathbf Y^{kw+s}\|_M^2 .
\label{eq:app_block_loss}
\end{equation}
This loss averages the squared defects across offsets and enters training
through an average over reference blocks. A bound on the largest defect
at a given offset on unseen surfaces requires additional control of
those blocks. The error estimate below applies to each rollout with its
own constants. A common estimate over a family of trajectories requires
bounds on $K_s$ and $\delta_s$ that are uniform over the admissible blocks
of that family, together with uniform lifting bounds for full-mesh
reconstruction. The refinement conditions are given below.

\subsection{Error within and across blocks}

Adding and subtracting $B_s(\mathbf Y^{kw})$ and applying
Assumption~\ref{ass:app_block} gives
\begin{equation}
e_M^{kw+s}\le K_s e_M^{kw}+\delta_s .
\label{eq:app_block_recursion}
\end{equation}
Setting $s=w$ on each complete block and iterating from the initial state
yields
\begin{equation}
e_M^{kw}\le K_w^k e_M^0+G_k\delta_w ,
\qquad
G_k=\sum_{j=0}^{k-1}K_w^j .
\label{eq:app_block_end}
\end{equation}
The empty sum is zero, and $G_k=k$ when $K_w=1$.
Substitution into Eq.~\eqref{eq:app_block_recursion} gives the reduced
error at every recorded frame, including intermediate frames for which the
network is evaluated only at the block start.

For $w=1$ on a uniform frame grid of spacing $\Delta t_{\mathrm f}$,
if $K_1\le1+L\Delta t_{\mathrm f}$ and
$\delta_1\le\Delta t_{\mathrm f}\,d$ with $L,d\ge0$,
Eq.~\eqref{eq:app_block_end} gives the one-step Gr\"onwall bound
$e_M^n\le e^{Lt_n}e_M^0+d(e^{Lt_n}-1)/L$ for $L>0$.
For $L=0$, the bound is $e_M^n\le e_M^0+t_nd$.

\subsection{Propagation through neural lifting}

For the fixed initial query and source coordinates, write
$\mathcal L_0(\mathbf y)=\mathcal L_\eta(\mathbf X^0,\mathbf Y^0,\mathbf y)$,
so that $\widehat{\mathbf X}^n=\mathcal L_0(\widehat{\mathbf Y}^n)$.
Assume that, for all $0\le n\le N_t$,
\begin{equation}
\|\mathcal L_0(\mathbf Y^n)-\mathbf X^n\|_N\le\varepsilon_{\mathrm{lift}},
\qquad
\|\mathcal L_0(\widehat{\mathbf Y}^n)-\mathcal L_0(\mathbf Y^n)\|_N
\le L_{\mathrm{lift}}e_M^n .
\label{eq:app_lift_conditions}
\end{equation}

\begin{theorem}[Reconstructed surface error]
\label{thm:app_rom_error_estimate}
Under Assumption~\ref{ass:app_block} and Eq.~\eqref{eq:app_lift_conditions},
the bound in Eq.~\eqref{eq:main_error_bound} holds for every recorded frame.
\end{theorem}
\begin{proof}
Inserting $\mathcal L_0(\mathbf Y^n)$ between the prediction and the numerical
reference gives
\begin{equation}
\|\widehat{\mathbf X}^n-\mathbf X^n\|_N
\le \|\mathcal L_0(\widehat{\mathbf Y}^n)-\mathcal L_0(\mathbf Y^n)\|_N
   +\|\mathcal L_0(\mathbf Y^n)-\mathbf X^n\|_N
\le L_{\mathrm{lift}}e_M^n+\varepsilon_{\mathrm{lift}} .
\label{eq:app_error_lifting_bound}
\end{equation}
Taking $n=kw+s$ and substituting
Eqs.~\eqref{eq:app_block_recursion} and~\eqref{eq:app_block_end}
proves the result.
\end{proof}

The neighborhood average in Eq.~\eqref{eq:rom_gno_transform} also gives an
explicit stability factor on query meshes with $n_i>0$ for every vertex.
Suppose $\kappa_\eta$ is $L_\kappa$-Lipschitz in its last argument for the
fixed initial coordinates. Applying Jensen's inequality to each neighborhood
average and summing over query vertices yields
\begin{equation}
\|\mathcal L_0(\mathbf y)-\mathcal L_0(\mathbf y')\|_N^2
\le L_\kappa^2\frac{M}{N}
   \max_{1\le j\le M}\left(\sum_{i:\,j\in\mathcal N_i}\frac{1}{n_i}\right)
   \|\mathbf y-\mathbf y'\|_M^2 .
\label{eq:app_lift_neighborhood}
\end{equation}
Thus the influence of a perturbed source point depends on how many query
neighborhoods use it and on its weight in each average.

\subsection{Comparison with the continuous flow}

Let $\mathbf X_\ast^n$ be the continuous solution evaluated at the same
material labels and frame times as the numerical reference. Suppose the
reference solver, with mesh size $h$, internal step $\Delta t_{\mathrm{sol}}$,
and orders $p,q>0$, satisfies
\begin{equation}
\max_{0\le n\le N_t}\|\mathbf X_\ast^n-\mathbf X^n\|_N
\le C_{\mathrm{sol}}(h^p+\Delta t_{\mathrm{sol}}^q).
\label{eq:app_error_fom_consistency}
\end{equation}
The triangle inequality adds this solver error to the right-hand side of
Eq.~\eqref{eq:main_error_bound} at each frame. The exponents $p$ and $q$
describe the numerical reference.

For a refinement family at fixed $t_{\max}$, let $J=\lfloor N_t/w\rfloor$
be the number of complete blocks. Assume $C_{\mathrm{sol}}$,
$L_{\mathrm{lift}}$, $\max_s K_s$, and $A=\max(1,K_w)^J$ are uniformly
bounded. Then $K_w^k\le A$ and $G_k\le JA$ for $k\le J$.
The error relative to the continuous solution tends to zero at the recorded
times if $h,\Delta t_{\mathrm{sol}}\to0$ and
\begin{equation}
e_M^0\to0,\qquad \varepsilon_{\mathrm{lift}}\to0,\qquad
\max_{0\le s\le w}\delta_s\to0,\qquad J\delta_w\to0 .
\label{eq:app_block_refinement}
\end{equation}
For example, on a uniform frame grid with block duration
$H=w\Delta t_{\mathrm f}\to0$, the conditions
$K_w\le e^{\lambda H}$ and $\delta_w=o(H)$ give
$A\le e^{\lambda t_{\max}}$ and $J\delta_w\to0$ for fixed $\lambda\ge0$.

\subsection{Reconstruction on different query meshes}

In Section~\ref{subsec:resolution_generalization}, every target mesh $d$
uses the same reference and predicted reduced trajectories from the
original mesh. Let $\varepsilon_{\mathrm{lift},d}$ denote the lifting
defect relative to the numerical trajectory on mesh $d$, and let
$L_{\mathrm{lift},d}$ be the corresponding sensitivity to the reduced
input. Equation~\eqref{eq:app_error_lifting_bound} gives
\begin{equation}
\|\widehat{\mathbf X}_d^n-\mathbf X_d^n\|_{N_d}
\le \varepsilon_{\mathrm{lift},d}+L_{\mathrm{lift},d}e_M^n ,
\label{eq:app_query_mesh_bound}
\end{equation}
where $N_d$ is the number of query vertices. Uniform bounds on the two
lifting quantities give a common estimate across the query meshes. Under
query refinement with a fixed reduced prediction, $e_M^n$ is shared by
all meshes. Convergence to the continuous surface follows along a joint
refinement for which the query reference error, the lifting defect, and
the propagated reduced error all tend to zero.

\section{Implementation}
\label{app:implementation}

All models are implemented in PyTorch and trained using NVIDIA GeForce
RTX~4090 GPUs.
For each initial surface, farthest point sampling selects the Lagrangian
points used for temporal prediction. Their vertex indices remain fixed
throughout the trajectory. At each block start, the current point positions
define the radius graph used for local message passing.

The time-stepper encodes geometric features with the harmonic embedding
($k=2\pi$) described in Section~\ref{subsec:timestepper}. The GNO encoder
transfers point features to a uniform $16\times16\times16$ Cartesian grid
on $[-1,1]^3$, the coordinate domain used to normalize the input surfaces.
Physics-Attention processes the latent features, and the GNO decoder maps
them back to the sampled points for velocity prediction. A separate neural
lifting operator reconstructs displacements at the target mesh vertices.
Table~\ref{tab:implementation_common} lists the network dimensions,
activation functions, and optimization settings.

For the fixed frame spacing $\Delta t_{\mathrm f}$ used to express the
training targets for each flow, the stored coordinates give the
difference $\mathbf D^h=\mathbf Y^{h+1}-\mathbf Y^h
=\Delta t_{\mathrm f}\mathbf U^h$. The implementation evaluates the
standardized frame-averaged velocity directly from this difference using
the correspondingly scaled statistics,
\begin{equation}
\mathcal S_{\mathrm v}(\mathbf U^h)
=
\bigl(\mathbf D^h-\Delta t_{\mathrm f}\boldsymbol\mu_{\mathrm v}\bigr)
\oslash
\bigl(\Delta t_{\mathrm f}\boldsymbol\sigma_{\mathrm v}\bigr).
\label{eq:normalized_velocity_implementation}
\end{equation}
Inverting the model output with the scaled statistics directly gives the
position increment $\Delta t_{\mathrm f}\widehat{\mathbf U}^h$ used in
the trajectory update.

\begin{table}[t]
\centering
\caption{Shared architecture and training settings for MCF and Willmore flow.}
\label{tab:implementation_common}
\small
\renewcommand{\arraystretch}{1.08}
\setlength{\tabcolsep}{6pt}
\begin{tabular*}{\linewidth}
{@{\extracolsep{\fill}}ll@{}}
\toprule
Setting & Value \\
\midrule
Harmonic frequency & $k=2\pi$ \\
Encoder / processor / decoder widths & $128\,/\,256\,/\,128$ \\
Lifting network hidden widths & $128,\,256$ \\
Hidden activations &
\begin{tabular}[t]{@{}l@{}}
ReLU in graph layers and the velocity head \\
GELU in temporal GNO kernels and latent FFN/gating layers \\
$\tanh$ in the lifting kernel
\end{tabular} \\
Velocity and lifting output layers & Linear \\
Optimizer & Adamax, learning rate $10^{-4}$, weight decay $10^{-6}$ \\
Learning-rate decay & Exponential, $\gamma=0.1^{1/(5\times10^{6})}$ \\
Batch size / training epochs & Time-stepper: $2/300$;\quad lifting: $1/10$ \\
\bottomrule
\end{tabular*}
\end{table}
For both flows, the time-stepper retains $15\%$ of the surface points and
predicts $w=10$ successive frame-averaged velocity fields per evaluation
(Table~\ref{tab:implementation_flow}). The reduced-graph radius
$r_{\mathrm{graph}}$ defines neighborhoods on the sampled surface,
$r_{\mathrm{GNO}}$ sets the search radius for transfers between the
sampled points and the latent grid, and $r_{\mathrm{lift}}$ sets the
neighborhood radius for reconstruction on the target mesh.
For MCF, these radii are $0.10$, $0.20$, and $0.05$, respectively, and
the processor uses 64 physical slices. For Willmore flow, the corresponding
radii are $0.23$, $0.20$, and $0.10$, with 32 physical slices.
The MCF sampling ratio and reduced-graph radius follow the sensitivity
study in Section~\ref{subsec:sampling_radius_sensitivity}.

\begin{table}
\centering
\caption{
Flow-specific configurations of MS-RPA-LNO.
$r_{\mathrm{graph}}$, $r_{\mathrm{GNO}}$, and $r_{\mathrm{lift}}$ denote the
reduced-graph, point--latent GNO, and neural-lifting GNO neighborhood radii,
respectively.
}
\label{tab:implementation_flow}

\small
\renewcommand{\arraystretch}{1.08}
\setlength{\tabcolsep}{6pt}

\begin{tabular*}{\linewidth}
{@{\extracolsep{\fill}}lcc@{}}
\toprule
Setting & MCF & Willmore flow \\
\midrule

Sampling ratio $\rho$
& 0.15
& 0.15 \\

Reduced-graph radius $r_{\mathrm{graph}}$
& 0.10
& 0.23 \\

Point--latent GNO radius $r_{\mathrm{GNO}}$
& 0.20
& 0.20 \\

Neural-lifting GNO radius $r_{\mathrm{lift}}$
& 0.05
& 0.10 \\

Physical slices $S$
& 64
& 32 \\

Prediction horizon $w$
& 10
& 10 \\

Latent grid resolution
& $16\times16\times16$
& $16\times16\times16$ \\

\bottomrule
\end{tabular*}
\end{table}

In the main comparisons, PointNet, GCN, Transolver, GINO, and GINOT use the same reference
trajectories, data splits, and evaluation horizons as MS-RPA-LNO. Each
baseline predicts $w=10$ consecutive frame-averaged velocities at every
mesh vertex in a single forward pass, with the same standardization and
trajectory update. Table~\ref{tab:baseline_implementation}
summarizes the architecture of each baseline. 

\begin{table}
\centering
\caption{
Architecture-specific settings of the baseline models.
Unless otherwise specified, the same configuration is used for MCF and
Willmore flow.
}
\label{tab:baseline_implementation}

\scriptsize
\renewcommand{\arraystretch}{1.10}
\setlength{\tabcolsep}{5pt}

\begin{tabular*}{\linewidth}
{@{\extracolsep{\fill}}p{0.12\linewidth}p{0.73\linewidth}}
\toprule
Model & Main configuration\\
\midrule

PointNet
&
Point-feature channels $64$--$128$--$1024$;
prediction head $1088$--$512$--$256$--$128$--$3w$;
learned $3\times3$ input transformation; feature transformation disabled.\\

GCN
&
Two graph-convolution layers with hidden dimension 64 and zero dropout;
graph radius $0.10$ for MCF and Willmore flow.\\

Transolver
&
Hidden dimension 256; 8 Transformer layers; 8 attention heads;
32 physical slices; MLP expansion ratio 2.\\

GINO
&
Two message-passing layers of width $128$ in both the encoder and decoder;
$16\times16\times16$ latent sampling grid, matching the grid resolution
of MS-RPA-LNO;
two Fourier layers with $32$ hidden channels;
a single $128$-to-$128$ pointwise feature projection.\\

GINOT
&
Branch width 128; 512 FPS anchor points with 64 local samples per anchor;
ball-query radius $0.10$;
4 attention heads;
1 branch cross-attention layer and 3 branch self-attention layers;
4 trunk cross-attention layers.\\

\bottomrule
\end{tabular*}
\end{table}








\printcredits


\bibliographystyle{unsrt}
\bibliography{cas-refs}

@inproceedings{elrefaie2024drivaernetpp,
  author    = {Elrefaie, Mohamed and Morar, Florin and Dai, Angela and Ahmed, Faez},
  title     = {{DrivAerNet++}: A Large-Scale Multimodal Car Dataset with Computational Fluid Dynamics Simulations and Deep Learning Benchmarks},
  booktitle = {Advances in Neural Information Processing Systems},
  volume    = {37},
  pages     = {499--536},
  year      = {2024},
  doi       = {10.52202/079017-0016}
}

@article{figueroa2006coupled,
  author  = {Figueroa, C. Alberto and Vignon-Clementel, Irene E. and Jansen, Kenneth E. and Hughes, Thomas J. R. and Taylor, Charles A.},
  title   = {A coupled momentum method for modeling blood flow in three-dimensional deformable arteries},
  journal = {Computer Methods in Applied Mechanics and Engineering},
  volume  = {195},
  number  = {41--43},
  pages   = {5685--5706},
  year    = {2006},
  doi     = {10.1016/j.cma.2005.11.011}
}

@article{burman2012fictitious,
  author  = {Burman, Erik and Hansbo, Peter},
  title   = {Fictitious domain finite element methods using cut elements: {II}. A stabilized {Nitsche} method},
  journal = {Applied Numerical Mathematics},
  volume  = {62},
  number  = {4},
  pages   = {328--341},
  year    = {2012},
  doi     = {10.1016/j.apnum.2011.01.008}
}

@article{demlow2009higher,
  author  = {Demlow, Alan},
  title   = {Higher-order finite element methods and pointwise error estimates for elliptic problems on surfaces},
  journal = {SIAM Journal on Numerical Analysis},
  volume  = {47},
  number  = {2},
  pages   = {805--827},
  year    = {2009},
  doi     = {10.1137/070708135}
}

@article{dziukelliott2007evolving,
  author  = {Dziuk, Gerhard and Elliott, Charles M.},
  title   = {Finite elements on evolving surfaces},
  journal = {IMA Journal of Numerical Analysis},
  volume  = {27},
  number  = {2},
  pages   = {262--292},
  year    = {2007},
  doi     = {10.1093/imanum/drl023}
}

@article{li2025geometricot,
  author  = {Li, Xinyi and Li, Zongyi and Kovachki, Nikola and Anandkumar, Anima},
  title   = {Geometric operator learning with optimal transport},
  journal = {Journal of Machine Learning Research},
  volume  = {26},
  number  = {282},
  pages   = {1--38},
  year    = {2025},
  url     = {https://jmlr.org/papers/v26/25-1380.html}
}

@article{kovacs2019mcf,
  author  = {Kov{\'a}cs, Bal{\'a}zs and Li, Buyang and Lubich, Christian},
  title   = {A Convergent Evolving Finite Element Algorithm for Mean
             Curvature Flow of Closed Surfaces},
  journal = {Numerische Mathematik},
  volume  = {143},
  number  = {4},
  pages   = {797--853},
  year    = {2019},
  doi     = {10.1007/s00211-019-01074-2}
}

@article{kovacs2021willmore,
  author  = {Kov{\'a}cs, Bal{\'a}zs and Li, Buyang and Lubich, Christian},
  title   = {A Convergent Evolving Finite Element Algorithm for
             {Willmore} Flow of Closed Surfaces},
  journal = {Numerische Mathematik},
  volume  = {149},
  number  = {3},
  pages   = {595--643},
  year    = {2021},
  doi     = {10.1007/s00211-021-01238-z}
}

@article{pan2018closure,
author = {Pan, Shaowu and Duraisamy, Karthik},
title = {Data-Driven Discovery of Closure Models},
journal = {SIAM Journal on Applied Dynamical Systems},
volume = {17},
number = {4},
pages = {2381-2413},
year = {2018},
doi = {10.1137/18M1177263},
URL = { 
        https://doi.org/10.1137/18M1177263
},
eprint = { 
        https://doi.org/10.1137/18M1177263
}
}

@article{chellappa2024closure,
title = {Accurate error estimation for model reduction of nonlinear dynamical systems via data-enhanced error closure},
journal = {Computer Methods in Applied Mechanics and Engineering},
volume = {420},
pages = {116712},
year = {2024},
issn = {0045-7825},
doi = {https://doi.org/10.1016/j.cma.2023.116712},
url = {https://www.sciencedirect.com/science/article/pii/S0045782523008356},
author = {Sridhar Chellappa and Lihong Feng and Peter Benner}
}

@article{liu2026ginot,
  title   = {Geometry-informed neural operator transformer for partial
             differential equations on arbitrary geometries},
  author  = {Liu, Qibang and Zhong, Weiheng and Meidani, Hadi and
             Abueidda, Diab and Koric, Seid and Geubelle, Philippe},
  journal = {Computer Methods in Applied Mechanics and Engineering},
  volume  = {451},
  pages   = {118668},
  year    = {2026},
  doi     = {10.1016/j.cma.2025.118668}
}

@article{li2023geofno,
  title={Fourier Neural Operator with Learned Deformations for {PDEs} on General Geometries},
  author={Li, Zongyi and Huang, Daniel Zhengyu and Liu, Burigede and Anandkumar, Anima},
  journal={Journal of Machine Learning Research},
  volume={24},
  number={388},
  pages={1--26},
  year={2023}
}

@article{wen2023reduced,
  title={Reduced-Order Modeling for Parameterized {PDEs} via Implicit Neural Representations},
  author={Wen, Tianshu and Lee, Kookjin and Choi, Youngsoo},
  journal={arXiv preprint arXiv:2311.16410},
  year={2023}
}

@article{berkooz1993proper,
  title={The Proper Orthogonal Decomposition in the Analysis of Turbulent Flows},
  author={Berkooz, Gal and Holmes, Philip and Lumley, John L.},
  journal={Annual Review of Fluid Mechanics},
  volume={25},
  number={1},
  pages={539--575},
  year={1993},
  publisher={Annual Reviews}
}

@article{hesthaven2022reduced,
  title={Reduced Basis Methods for Time-Dependent Problems},
  author={Hesthaven, Jan S. and Pagliantini, Cecilia and Rozza, Gianluigi},
  journal={Acta Numerica},
  volume={31},
  pages={265--345},
  year={2022},
  publisher={Cambridge University Press},
  doi={10.1017/S0962492922000058}
}

@article{chaturantabut2010nonlinear,
  title={Nonlinear Model Reduction via Discrete Empirical Interpolation},
  author={Chaturantabut, Saifon and Sorensen, Danny C.},
  journal={SIAM Journal on Scientific Computing},
  volume={32},
  number={5},
  pages={2737--2764},
  year={2010},
  publisher={SIAM}
}

@article{lee2020model,
  title={Model Reduction of Dynamical Systems on Nonlinear Manifolds Using Deep Convolutional Autoencoders},
  author={Lee, Kookjin and Carlberg, Kevin T.},
  journal={Journal of Computational Physics},
  volume={404},
  pages={108973},
  year={2020},
  publisher={Elsevier},
  doi={10.1016/j.jcp.2019.108973}
}

@article{peherstorfer2015dynamic,
  title={Dynamic Data-Driven Reduced-Order Models},
  author={Peherstorfer, Benjamin and Willcox, Karen},
  journal={Computer Methods in Applied Mechanics and Engineering},
  volume={291},
  pages={21--41},
  year={2015},
  publisher={Elsevier},
  doi={10.1016/j.cma.2015.03.018}
}

@article{guo2019data,
  title={Data-Driven Reduced Order Modeling for Time-Dependent Problems},
  author={Guo, Mengwu and Hesthaven, Jan S.},
  journal={Computer Methods in Applied Mechanics and Engineering},
  volume={345},
  pages={75--99},
  year={2019},
  publisher={Elsevier}
}

@inproceedings{pfaff2021learning,
  title={Learning Mesh-Based Simulation with Graph Networks},
  author={Pfaff, Tobias and Fortunato, Meire and Sanchez-Gonzalez, Alvaro and Battaglia, Peter W.},
  booktitle={International Conference on Learning Representations},
  year={2021}
}

@inproceedings{chen2023crom,
  title={CROM: Continuous Reduced-Order Modeling of PDEs Using Implicit Neural Representations},
  author={Chen, Peter Yichen and Xiang, Jinxu and Cho, Dong Heon and Chang, Yue and Pershing, G. A. and Maia, Henrique Teles and Chiaramonte, Maurizio M. and Carlberg, Kevin and Grinspun, Eitan},
  booktitle={International Conference on Learning Representations},
  year={2023}
}

@article{bretin2022learning,
  title={Learning Phase Field Mean Curvature Flows with Neural Networks},
  author={Bretin, Elie and Denis, Roland and Masnou, Simon and Terii, Garry},
  journal={Journal of Computational Physics},
  volume={470},
  pages={111579},
  year={2022},
  publisher={Elsevier},
  doi={10.1016/j.jcp.2022.111579}
}

@inproceedings{novello2023neural,
  title={Neural Implicit Surface Evolution},
  author={Novello, Tiago and da Silva, Vinicius and Schardong, Guilherme and Schirmer, Luiz and Lopes, Helio and Velho, Luiz},
  booktitle={Proceedings of the IEEE/CVF International Conference on Computer Vision},
  pages={14279--14289},
  year={2023}
}

@article{deckelnick2005computation,
  title={Computation of geometric partial differential equations and mean curvature flow},
  author={Deckelnick, Klaus and Dziuk, Gerhard and Elliott, Charles M},
  journal={Acta numerica},
  volume={14},
  pages={139--232},
  year={2005},
  publisher={Cambridge University Press}
}

@article{dziuk2013finite,
  title={Finite element methods for surface {PDEs}},
  author={Dziuk, Gerhard and Elliott, Charles M},
  journal={Acta Numerica},
  volume={22},
  pages={289--396},
  year={2013},
  publisher={Cambridge University Press}
}

@article{osher1988fronts,
  title={Fronts propagating with curvature-dependent speed: Algorithms based on Hamilton-Jacobi formulations},
  author={Osher, Stanley and Sethian, James A},
  journal={Journal of computational physics},
  volume={79},
  number={1},
  pages={12--49},
  year={1988},
  publisher={Elsevier}
}

@inproceedings{taubin1995signal,
  title={A signal processing approach to fair surface design},
  author={Taubin, Gabriel},
  booktitle={Proceedings of the 22nd annual conference on Computer graphics and interactive techniques},
  pages={351--358},
  year={1995}
}

@incollection{bobenko2005discrete,
  title={Discrete willmore flow},
  author={Bobenko, Alexander I and Schr{\"o}der, Peter},
  booktitle={ACM SIGGRAPH 2005 Courses},
  publisher={Association for Computing Machinery},
  pages={5--es},
  year={2005}
}

@article{helfrich1973elastic,
  title={Elastic properties of lipid bilayers: theory and possible experiments},
  author={Helfrich, Wolfgang},
  journal={Zeitschrift f{\"u}r Naturforschung c},
  volume={28},
  number={11-12},
  pages={693--703},
  year={1973},
  publisher={Verlag der Zeitschrift f{\"u}r Naturforschung}
}

@article{barrett2008parametric,
  title={Parametric approximation of Willmore flow and related geometric evolution equations},
  author={Barrett, John W and Garcke, Harald and N{\"u}rnberg, Robert},
  journal={SIAM Journal on Scientific Computing},
  volume={31},
  number={1},
  pages={225--253},
  year={2008},
  publisher={SIAM}
}

@incollection{dziuk1988finite,
  title     = {Finite elements for the {Beltrami} operator on arbitrary surfaces},
  author    = {Dziuk, Gerhard},
  editor    = {Hildebrandt, Stefan and Leis, Rolf},
  booktitle = {Partial Differential Equations and Calculus of Variations},
  series    = {Lecture Notes in Mathematics},
  volume    = {1357},
  pages     = {142--155},
  year      = {1988},
  publisher = {Springer},
  doi       = {10.1007/BFb0082865}
}

@inproceedings{hao2023gnot,
  title={Gnot: A general neural operator transformer for operator learning},
  author={Hao, Zhongkai and Wang, Zhengyi and Su, Hang and Ying, Chengyang and Dong, Yinpeng and Liu, Songming and Cheng, Ze and Song, Jian and Zhu, Jun},
  booktitle={International conference on machine learning},
  pages={12556--12569},
  year={2023},
  organization={PMLR}
}

@article{kovachki2023neural,
  title={Neural operator: Learning maps between function spaces with applications to pdes},
  author={Kovachki, Nikola and Li, Zongyi and Liu, Burigede and Azizzadenesheli, Kamyar and Bhattacharya, Kaushik and Stuart, Andrew and Anandkumar, Anima},
  journal={Journal of Machine Learning Research},
  volume={24},
  number={89},
  pages={1--97},
  year={2023}
}

@misc{femus,
  author       = {Aulisa, Eugenio and Bn{\`a}, Simone and Bornia, Giorgio},
  title        = {{FEMuS}: An open-source finite element {C++} library for multiphysics simulations},
  howpublished = {\url{https://github.com/FeMTTU/femus}},
  note         = {Commit: df1203c; LGPL-2.1 license; accessed 18 May 2026},
}

@inproceedings{qi2017pointnet,
  title={Pointnet: Deep learning on point sets for 3d classification and segmentation},
  author={Qi, Charles R and Su, Hao and Mo, Kaichun and Guibas, Leonidas J},
  booktitle={Proceedings of the IEEE conference on computer vision and pattern recognition},
  pages={652--660},
  year={2017}
}

@inproceedings{qi2017neurips-pointnet,
  title     = {{PointNet++: Deep Hierarchical Feature Learning on Point Sets in a Metric Space}},
  author    = {Qi, Charles Ruizhongtai and Yi, Li and Su, Hao and Guibas, Leonidas},
  booktitle = {Neural Information Processing Systems},
  year      = {2017},
  pages     = {5099-5108},
  url       = {https://mlanthology.org/neurips/2017/qi2017neurips-pointnet/}
}

@inproceedings{kipf2017iclr-semi,
  title     = {{Semi-Supervised Classification with Graph Convolutional Networks}},
  author    = {Kipf, Thomas N. and Welling, Max},
  booktitle = {International Conference on Learning Representations},
  year      = {2017},
  url       = {https://mlanthology.org/iclr/2017/kipf2017iclr-semi/}
}

@inproceedings{10.2312:3DOR/3DOR11/079-088,
booktitle = {Eurographics Workshop on 3D Object Retrieval},
editor = {H. Laga and T. Schreck and A. Ferreira and A. Godil and I. Pratikakis and R. Veltkamp},
title = {{SHREC '11 Track: Shape Retrieval on Non-rigid 3D Watertight Meshes}},
author = {Lian, Z. and Godil, A. and Ohkita, Y. and Ohishi, Y. and Porikli, F. and Reuter, M. and Sipiran, I. and Smeets, D. and Suetens, P. and Tabia, H. and Vandermeulen, D. and Bustos, B. and Daoudi, M. and Hermans, J. and Kawamura, S. and Kurita, Y. and Lavoué, G. and Nguyen, H. V. and Ohbuchi, R.},
year = {2011},
publisher = {The Eurographics Association},
ISSN = {1997-0463},
ISBN = {978-3-905674-31-6},
DOI = {10.2312/3DOR/3DOR11/079-088}
}

@article{zhou2016thingi10k,
  title={{Thingi10K}: A Dataset of 10,000 {3D}-Printing Models},
  author={Zhou, Qingnan and Jacobson, Alec},
  journal={arXiv preprint arXiv:1605.04797},
  year={2016}
}

@inproceedings{wu2024icml-transolver,
  title     = {{Transolver: A Fast Transformer Solver for PDEs on General Geometries}},
  author    = {Wu, Haixu and Luo, Huakun and Wang, Haowen and Wang, Jianmin and Long, Mingsheng},
  booktitle = {International Conference on Machine Learning},
  year      = {2024},
  pages     = {53681-53705},
  volume    = {235},
  url       = {https://mlanthology.org/icml/2024/wu2024icml-transolver/}
}

@article{li2023geometry,
  title={Geometry-informed neural operator for large-scale 3d pdes},
  author={Li, Zongyi and Kovachki, Nikola and Choy, Chris and Li, Boyi and Kossaifi, Jean and Otta, Shourya and Nabian, Mohammad Amin and Stadler, Maximilian and Hundt, Christian and Azizzadenesheli, Kamyar and others},
  journal={Advances in Neural Information Processing Systems},
  volume={36},
  pages={35836--35854},
  year={2023}
}

@article{li2020neural,
  title={Neural operator: Graph kernel network for partial differential equations},
  author={Li, Zongyi and Kovachki, Nikola and Azizzadenesheli, Kamyar and Liu, Burigede and Bhattacharya, Kaushik and Stuart, Andrew and Anandkumar, Anima},
  journal={arXiv preprint arXiv:2003.03485},
  year={2020}
}

@article{ZHANG2026104051,
title = {ADPINet: Attention-based discrete physics-informed network for solving geometric {PDEs}},
journal = {Computer-Aided Design},
volume = {194},
pages = {104051},
year = {2026},
issn = {0010-4485},
doi = {https://doi.org/10.1016/j.cad.2026.104051},
url = {https://www.sciencedirect.com/science/article/pii/S0010448526000217},
author = {Ting Zhang and Hanchao Liu and Shengjun Liu and Xinru Liu}
}

@article{liu2025ms,
  title={MS-IUFFNO: Multi-scale implicit U-net enhanced factorized Fourier neural operator for solving geometric {PDEs}},
  author={Liu, Shengjun and Liu, Hanchao and Zhang, Ting and Liu, Xinru},
  journal={Computer Methods in Applied Mechanics and Engineering},
  volume={437},
  pages={117761},
  year={2025},
  publisher={Elsevier}
}

@article{lu2021deeponet,
  title   = {Learning nonlinear operators via {DeepONet} based on the universal approximation theorem of operators},
  author  = {Lu, Lu and Jin, Pengzhan and Pang, Guofei and Zhang, Zhongqiang and Karniadakis, George Em},
  journal = {Nature Machine Intelligence},
  volume  = {3},
  number  = {3},
  pages   = {218--229},
  year    = {2021},
  doi     = {10.1038/s42256-021-00302-5}
}

@inproceedings{li2021iclr-fourier,
  title     = {{Fourier Neural Operator for Parametric Partial Differential Equations}},
  author    = {Li, Zongyi and Kovachki, Nikola Borislavov and Azizzadenesheli, Kamyar and Liu, Burigede and Bhattacharya, Kaushik and Stuart, Andrew and Anandkumar, Anima},
  booktitle = {International Conference on Learning Representations},
  year      = {2021},
  url       = {https://mlanthology.org/iclr/2021/li2021iclr-fourier/}
}

@article{brunton2024promising,
  title={Promising directions of machine learning for partial differential equations},
  author={Brunton, Steven L. and Kutz, J. Nathan},
  journal={Nature Computational Science},
  volume={4},
  pages={483--494},
  year={2024},
  doi={10.1038/s43588-024-00643-2}
}

@article{rumpf2026hybrid,
  title={A hybrid minimizing movement and neural network approach to {Willmore} flow},
  author={Rumpf, Martin and Sassen, Josua and Smoch, Christoph},
  journal={Interfaces and Free Boundaries},
  year={2026},
  doi={10.4171/IFB/563}
}

@misc{bretin2026lightweight,
  title={Learning the {Willmore} flow with a lightweight neural operator},
  author={Bretin, Elie and Denis, Roland and Eto, Tokuhiro and Masnou, Simon},
  howpublished={arXiv preprint 2610.03534},
  year={2026},
  doi={10.48550/arXiv.2610.03534}
}



\end{document}